\documentclass[10pt,twocolumn,letterpaper]{article}

\usepackage[pagenumbers]{cvpr} 

\usepackage{amsmath,amssymb}
\usepackage{graphicx}
\usepackage{tikz}                
\usepackage{booktabs}
\usepackage{multirow}
\usepackage{subcaption}
\usepackage{xcolor}
\usepackage{colortbl}%
\usepackage{tabularx}
\usepackage{xspace}
\usepackage{microtype}
\usepackage{url}

\definecolor{cvprblue}{rgb}{0.21,0.49,0.74}
\usepackage[pagebackref,breaklinks,colorlinks,allcolors=cvprblue]{hyperref}
\graphicspath{{figures/}}

\newcommand{\method}{Dwell3R\xspace}           
\newcommand{\methodplain}{Dwell3R}             
\newcommand{\graft}{GRAFT\xspace}              
\newcommand{\graftfw}{\graft} 
\newcommand{\humanthreer}{Human3R\xspace}
\newcommand{\unish}{UniSH\xspace}
\newcommand{\joshthreer}{JOSH3R\xspace}
\newcommand{\unicon}{UniCon3R\xspace}

\newcommand{\state}{human memory\xspace}      
\newcommand{\lingbot}{LingBot-Map\xspace}      
\newcommand{\tsdf}{TSDF\xspace}
\newcommand{\nspnet}{NSPNet\xspace}                  
\newcommand{\bank}{\set{B}}                      
\newcommand{\probeset}{\set{P}}

\newcommand{\rich}{RICH\xspace}
\newcommand{\hsihard}{HSI-Hard\xspace}         
\newcommand{\bedlamtwo}{BEDLAM2\xspace}
\newcommand{\mamma}{MAMMA\xspace}
\newcommand{\smplx}{SMPL-X\xspace}
\newcommand{\prox}{PROX\xspace}
\newcommand{\embod}{EmbodMocap\xspace}     
\newcommand{\trumans}{TRUMANS\xspace}
\newcommand{\cmark}{\textcolor{green!55!black}{\ensuremath{\checkmark}}}   
\newcommand{\xmark}{\textcolor{red!75!black}{\ensuremath{\times}}}
\newcommand{\circledata}{CIRCLE\xspace}
\newcommand{\chairsdata}{CHAIRS\xspace}
\newcommand{\egobody}{EgoBody\xspace}
\newcommand{\sloper}{SLOPER4D\xspace}
\newcommand{\threedpw}{3DPW\xspace}
\newcommand{\qstar}{\ensuremath{\scriptstyle\bigstar}}%

\newcommand{\contactf}{contact F1\xspace}
\newcommand{\pampjpe}{PA-MPJPE\xspace}
\newcommand{\wampjpe}{WA-MPJPE\xspace}

\newcommand{\mat}[1]{\mathbf{#1}}
\newcommand{\vect}[1]{\mathbf{#1}}
\newcommand{\set}[1]{\mathcal{#1}}
\newcommand{\real}[1]{\mathbb{R}^{#1}}
\newcommand{\pose}{\boldsymbol{\theta}}
\newcommand{\shape}{\boldsymbol{\beta}}
\newcommand{\trans}{\vect{t}}
\newcommand{\hparams}{\mat{\Theta}}            
\newcommand{\scene}{\set{S}}                   
\newcommand{\hmem}{\mat{M}^{H}}                

\newcommand{\new}[1]{\iftoggle{cvprfinal}{#1}{\textcolor{red}{#1}}}
\newcommand{\venue}[1]{{\scriptsize (#1)}}

\newcommand{\hsifigdir}{figures/hsihard_frames}

\def\confName{CVPR}
\def\confYear{2027}

\title{\method: Streaming 4D Human--Scene Reconstruction with \\ Persistent Spatiotemporal Memory}

\author{Pradyumna YM\textsuperscript{1,2} \quad Yuxuan Xue\textsuperscript{4,\dag} \quad Xianghui Xie\textsuperscript{1,2,3} \quad Istv{\'a}n S{\'a}r{\'a}ndi\textsuperscript{1,2} \quad Gerard Pons-Moll\textsuperscript{1,2,3}\\[5pt]
{\normalsize \textsuperscript{1}University of T\"ubingen \quad \textsuperscript{2}T\"ubingen AI Center}\\[1pt]
{\normalsize \textsuperscript{3}Max Planck Institute for Informatics, Saarland Informatics Campus \quad \textsuperscript{4}Impossible Inc.}\\[3pt]
{\small \textsuperscript{\dag}Corresponding Author \quad \url{https://pradyumnaym.github.io/dwell3r}}}

\iftoggle{cvprfinal}{\hypersetup{pdftitle={\methodplain: Streaming 4D Human-Scene Reconstruction with Persistent Spatiotemporal Memory}, pdfauthor={Pradyumna YM, Yuxuan Xue, Xianghui Xie, Istv\'an S\'ar\'andi, Gerard Pons-Moll}}}{}

\begin{document}
\makeatletter
\twocolumn[{%
  \@maketitle
  \vspace{-24pt}
  \begin{center}
    \includegraphics[width=\textwidth]{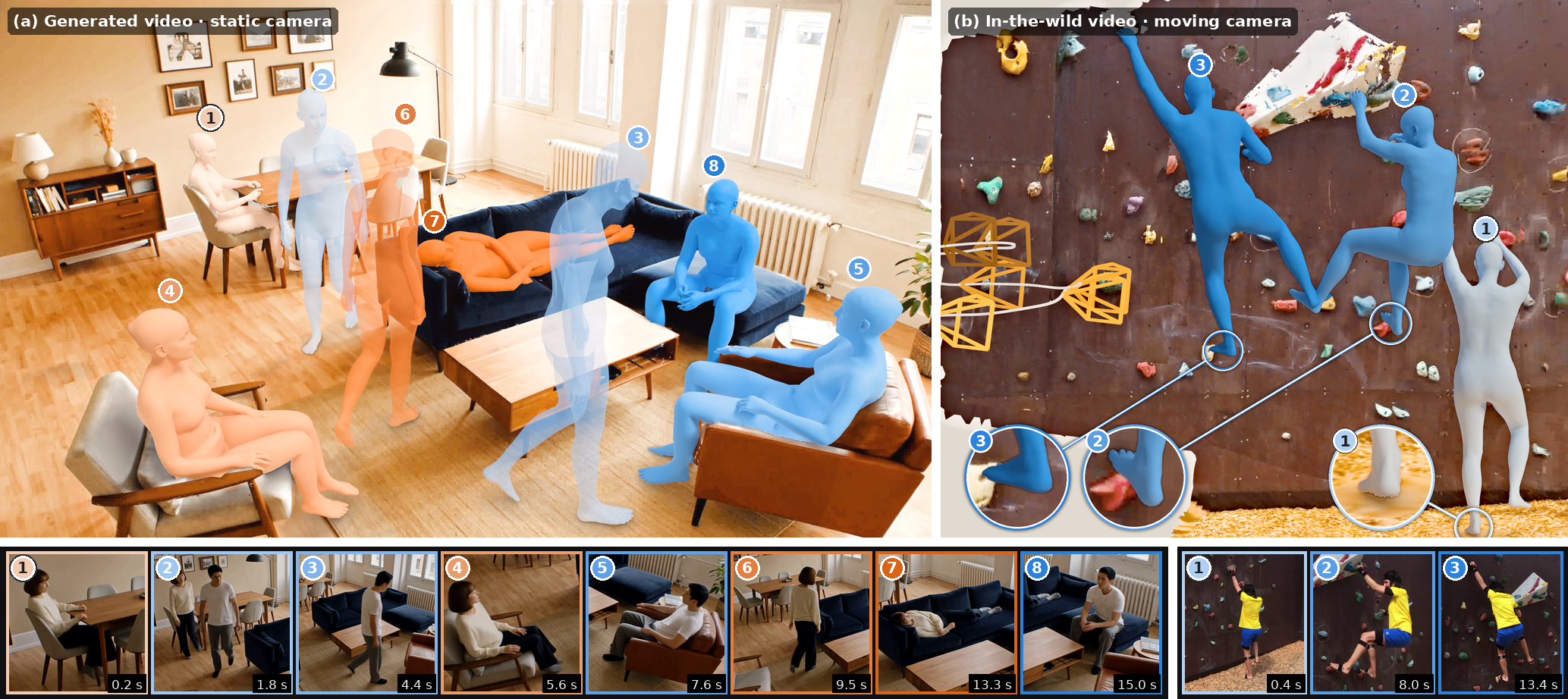}
    \vspace{-12pt}
    \captionof{figure}{Given video streams from (a) video generation, or (b) in-the-wild video, \method{} reconstructs the humans, the scene with all observed geometry, and their interactions. 
      Numbers link input frames to
      reconstructed poses in time order. See the supplementary video.}
    \label{fig:teaser}
  \end{center}
}]
\makeatother

\begin{abstract}

Humans constantly interact with the scene, and their bodies occlude the surfaces they touch.
Reconstructing human--scene interaction from monocular video therefore requires scene geometry that is often
invisible in the current frame, such as the chair under a seated human.
Current video methods carry temporal context in latent states but do not reason explicitly about the geometry
between body and scene, so their bodies float above or penetrate the surfaces.
Frame-based methods resolve each body against explicit scene geometry, but ignore what earlier frames have shown
about both the scene and the human, so they must guess occluded surfaces and produce temporally inconsistent motion.
We present \method, a streaming method that reconstructs humans, scene, camera and contact from a monocular RGB
stream with two complementary memories.
A scene memory accumulates scene observations over the stream and returns, for any 3D query, the closest scene
surface point and its normal, including on surfaces the human currently occludes.
A human memory for each tracked human carries pose and contact evidence across frames.
At every frame, \method{} queries the scene memory at body points to extract exactly what matters for interaction,
namely contact and distance to the surface, and combines this with the human memory to correct the pose.
We also introduce \hsihard, a benchmark of videos with exact geometry and
contact annotations, controlled occlusion, truncation, and camera motion.
\method{} achieves contact F1 scores of 0.417 on \hsihard{} and 0.605 on
\rich{}, 1.8$\times$ and 1.9$\times$ those of the strongest video baseline,
respectively, with better pose and smoother motion. A single RGB stream through \method{} gives better pseudo-labels for the \embod{} videos than the dataset's own
two-camera RGB-D optimisation.
\end{abstract}

\section{Introduction}
\label{sec:intro}
\textit{To reconstruct how humans dwell in any scene, a model must dwell on what it has seen.}

Humans rarely move through empty space: we sit, lean, brace, and reach against
the surrounding scene. These contacts reveal both the action and the surfaces
that support it. They are also essential for learning humanoid skills from
video~\citep{fu2025humanplus,allshire2025videomimic}. We study
 \emph{streaming
human--scene reconstruction}: from a monocular RGB stream, recover humans,
scene, camera, and contacts at every frame (\cref{fig:teaser}). The challenge is that 
interaction hides its own evidence: the body occludes the surface it touches,
the scene occludes the body, and the clearest evidence may occur only in an
earlier frame.

Single-frame human--scene methods
\citep{hassan2019resolving,weng2021holistic,ym2025physic,ym2026graft}
explicitly resolve the body against scene geometry, but they ignore what the other frames have observed about
the scene and about the human. A surface hidden by the body was often visible earlier, yet these methods must
guess it again by inpainting the human away \citep{ym2025physic,ym2026graft}, at a cost of seconds per frame. A
pose or contact that was clear before the human became occluded is likewise lost, and the independent estimates
are temporally inconsistent.
Video HSI methods such as 
\humanthreer{}~\citep{chen2025human3r} and
\unish{}~\citep{li2026unish} preserve temporal context in latent states or clip
features, but do not explicitly reason about the geometric human--scene relations, so their reconstructed bodies may float
above or penetrate the scene.

Our key insight is that contact-aware video reconstruction needs persistent
memory for \emph{both} sides of the interaction. A scene memory preserves surfaces as they become occluded and
answers \emph{where the body can meet the scene}; a human memory preserves \emph{how that body's pose and
contact have evolved}. The two meet in explicit 3D geometry, where body-to-surface contact is evaluated directly.

We realise this idea with a \emph{Neural Surface Probe Network} (\nspnet) for the scene and a persistent memory token for the human, the
central component of \method{}. \nspnet{} stores the scene observations
of all frames so far in a voxel bank, without fusing them prematurely. A learned keep head rejects noisy
observations, and a learned read head returns the closest surface point and normal for each body probe, which
connects the two memories.
In parallel to scene memory, each tracked human carries a persistent human memory whose gated read and write operations condition refinement on earlier pose and interaction evidence.

Existing benchmarks lack diverse contact and camera motion, and none offers controlled occlusion with exact
ground truth. \rich{}~\citep{huang2022capturing} provides contact ground truth, but mostly records humans on flat
floors with static cameras. We therefore
introduce \hsihard{}, built from captured 3D interactions in
\circledata{}~\citep{araujo2023circlecapturerichcontextual} and
\chairsdata{}~\citep{jiang2023fullbodyarticulatedhumanobjectinteraction}, placed
in furnished indoor scenes and re-synthesised with a video world
model~\citep{nvidia2026cosmos3omnimodalworld}. Its geometry and contacts are
exact by construction, also while the human is occluded or truncated, and occlusion, truncation and camera
motion are controlled.

\method{} reaches 1.8$\times$ and 1.9$\times$ the \contactf{} of the strongest video baseline on \hsihard{} and
\rich{}, and improves over frame-by-frame reconstruction by 46\% relative on \hsihard{}, with smoother motion and
more accurate pose. On \embod{}~\citep{wang2026embodmocap}, its outputs give better pseudo-labels than the
released labels, which are optimised offline from two RGB-D cameras.
In summary, we contribute:

\begin{itemize}
  \item \textbf{\nspnet}, a scene memory that reasons about interaction by returning the closest surface point and normal
  for each body probe from noisy accumulated observations;
  \item \textbf{\method}, a 4D human--scene reconstruction system that couples it with gated per-human
  memories in a single streaming pass, accurate enough that its outputs replace labels optimised from two RGB-D
  cameras;
  \item \textbf{\hsihard}, a video benchmark of human--scene interaction in furnished
  indoor scenes, with exact contact ground truth and controlled occlusion,
  truncation, and camera motion.
\end{itemize}

\section{Related Work}
\label{sec:related}

\noindent\textbf{Human--scene interaction reconstruction.}
Related reconstruction methods recover human surface detail from depth
\citep{xue2023nsf}, geometry through generative image priors
\citep{xue2024human3diffusion,xue2025gen3diffusion,xue2026georelight}, and
non-rigid motion from event contours \citep{xue2022event,xue2024elnr}.
Monocular human mesh recovery estimates world-grounded motion from video
\citep{kocabas2019vibe,wham:cvpr:2024}, but typically models only the ground
plane. Early interaction methods instead fit or place bodies in a scene scan
using contact and interpenetration constraints
\citep{hassan2019resolving,hassan2021populating,zhang2020place}. Joint
human--scene reconstruction has since been addressed per image
\citep{weng2021holistic,yi2022humanaware,ym2025physic}, with frame-based
refinement from image or scene evidence
\citep{wang2023refit,corona2022learned,ym2026graft}, and by
sequence-level optimisation
\citep{xue2024hsr,liu2025joint,kang2026crowd4d,cao2026hsimul3r,wang2026crisp}.
Feed-forward systems align separately trained human and scene priors
\citep{kim2026harmoni,shi2026show}, while contact is predicted as body labels \citep{lin2026graphicontact}
or fed back as a latent cue into online reconstruction
\citep{sur2026unicon3rcontactaware3dhumanscene}, without being enforced
against an explicit surface.
Related monocular HOI methods reconstruct a human with a manipulated object
\citep{xie22chore,xie2023vistracker,xie2024InterTrack,xie2026cari4d,zhang2026tho,xue2026rhino,huang2026repho,zhao2026hahoi,nam2026horia, xie2024rhobin},
rather than contact with the surrounding scene. In contrast, \method{} is
causal and resolves each body against explicit scene observations accumulated
over the stream, including surfaces hidden by the human in the current frame.

\noindent\textbf{Streaming 4D reconstruction with humans.}
Pointmap models enable feed-forward multi-view reconstruction
\citep{dust3r_cvpr24,keetha2026mapanything,wang2025p3} and recurrent processing
of image streams \citep{chen2026geometric,wang2025spann3r,wang2025continuous,
point3r,long3r}, alongside depth fusion
\citep{10.1145/3596711.3596726,Weder_2020_CVPR,Weder_2021_CVPR}. Recent variants improve long-horizon stability through
controlled state updates
\citep{chen2026ttt3r,ren2026stategate,jin2026filt3r,li2026recal3r,
baek2026info3r,li2026bat3r}, structured memories
\citep{liu2026mem3r,li2026raypointer,zhang2026slot3r}, bounded attention
\citep{xu2026framevggt,cheng2026horizonstream}, or persistent spatial tokens
\citep{li2026s2tok}. These geometry-only models have no body representation.
Humans have entered scene reconstruction through offline optimisation given a single image
\citep{ym2025physic, weng2021holistic}, monocular videos~\citep{xue2024hsr,liu2025joint}, or multi-view images
\citep{mueller2024hsfm,liu2026trophies}, online, clip-level or multi-view feed-forward models
\citep{chen2025human3r,li2026unish,lyu2026reviv,Rojas_2025_ICCV} and dynamic Gaussian
reconstruction \citep{abe2026gush3r}. Yet feed-forward models read out bodies beside the
scene rather than use its explicit surface to correct contact. \method{} instead
keeps bounded scene evidence and learns to answer the geometric probes of a
frozen interaction refiner.

\noindent\textbf{Benchmarks and data.}
Real human--scene datasets cover complementary but incomplete settings.
\prox{} \citep{hassan2019resolving} provides sparse motion-capture frames.
\rich{} \citep{huang2022capturing} uses mostly static cameras; and Nymeria
\citep{nymeria24} and \egobody{} \citep{zhang2022egobody} derive bodies from
wearable sensing or imperfect fits, and \sloper{}~\citep{Dai_2023_CVPR}
targets urban-scale 4D capture rather than precise contact. \embod{}~\citep{wang2026embodmocap} uses
two moving RGB-D phones, SituHOI~\citep{wang2026situhoi} records one moving
RGB-D camera but lacks contact labels, and ACE-Data-0~\citep{cao2026acedata0}
provides aligned contact in two instrumented environments. Interaction captures
with exact contact focus on a single object in a capture stage
\citep{zhang2022couch,jiang2023fullbodyarticulatedhumanobjectinteraction, bhatnagar22behave} with limited scene diversity.
Registration~\citep{kostyrko2026avaimg} and dataset-standardisation tools
\citep{xue2025hoiblender} facilitate the reuse of human assets and interaction recordings.
Controllable synthesis varies object geometry~\citep{he2026geoedit},
lighting~\citep{ma2026livelight}, reference motion~\citep{ma2026fastvmt}, and
event-camera data~\citep{hu2026controlevents}.
Structured finetuning supports adapting pretrained generative models to downstream
tasks~\citep{qiu2023oft,liu2024boft}.
Synthetic datasets scale human imagery~\cite{black2023bedlam,tesch2025bedlam2, xue2025infinihuman} or furnished-scene interactions
\citep{jiang2024truman,wang2022humanise,
araujo2023circlecapturerichcontextual,inhabit2026, xie2023template_free}, but do not jointly control video occlusion, truncation and camera motion. \hsihard{} targets this gap with
exact contact and controlled capture conditions, and uses a video world model
\citep{nvidia2026cosmos3omnimodalworld} to reduce the synthetic appearance gap.

\section{Preliminaries: GRAFT}
\label{sec:prelim}

We build on \graft~\citep{ym2026graft}, a feed-forward model that reconstructs human-scene interaction from a single RGB image, by iteratively refining the estimated human with human-scene probes to the reconstructed scene geometry.

\noindent\textbf{Geometric probes.}
\graft represents the local relation between a body and its surrounding scene using body-anchored probes. The probe set
$\probeset=\{\vect{p}_r\}$ contains query positions at body joints
and sampled vertices. Each $\vect{p}_r\in\probeset$ retrieves the closest
scene point $\vect{p}^{*}_r\in\scene$ and its normal $\vect{n}^{*}_r$ which are then encoded via Learnable Fourier features~\citep{li2021learnable} into a probe feature $\vect{f}_r\in\mathbb{R}^{d}$. Aggregating these features together, we obtain a scene probe feature tensor $\mat{F}^{P}$.

\noindent\textbf{Iterative refinement.}
On each refinement iteration $k$, GRAFT applies self-attention among the probe tokens $\mathbf{F}^P$ and
cross-attention to local image features $\mat{V}^{(k)}$ sampled at their
projected body anchors. Lightweight heads $\Psi$ then decode corrective pose,
translation, and shape updates:
\begin{equation}
  \label{eq:refine}
  \begin{aligned}
    \hparams^{(k+1)}
      = \hparams^{(k)}+\Psi\!\left(\operatorname{Transformer}\!\left(
           \mat{F}^{P,(k)},\mat{V}^{(k)}
         \right)\right)
  \end{aligned}
\end{equation}
After every update, \graft recomputes $\probeset$ and $\mat{F}^{P}$ and
resamples the image features for the updated body.
Repeating this loop with shared weights lets
the model progressively correct contact and penetration while remaining
grounded in the observed scene geometry. However, \graft resolves every frame
from only the current scene and human evidence which is ill-posed under heavy occlusions. 
In video, human and camera movement provides additional information that allows reasoning human-scene interaction for current frame beyond visible regions. Our key idea is to design a persistent spatiotemporal memory for more accurate scene probing and human refinement. 

\section{Method}
\label{sec:method}
\begin{figure*}[t]
\centering
\includegraphics[width=\linewidth]{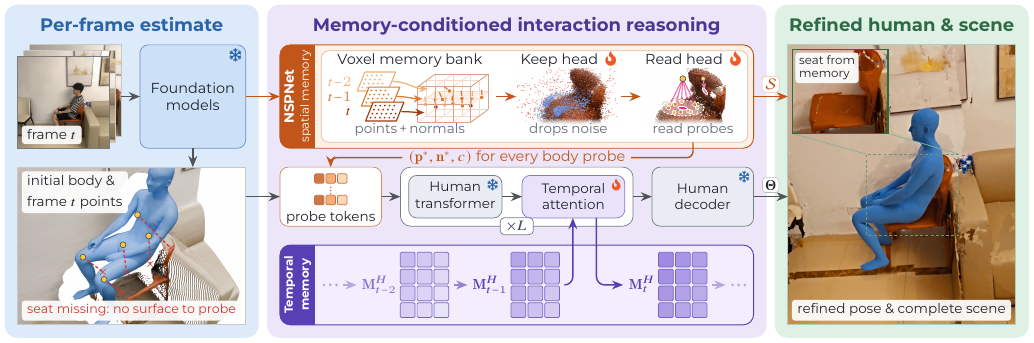}
\vspace{-2mm}
\caption{\textbf{Overview of \method{}.} \emph{Left:} frozen foundation models initialise the body
  and the current frame's points; the seat under the human is not visible in this frame.
  \emph{Middle:} \nspnet{}, the scene memory, keeps the observations of the stream in a voxel bank,
  rejects inconsistent observations with a learned keep head, and answers each body probe with a surface point and normal with learned memory read head. 
  In parallel to scene memory, a compact human memory token is
  read, gated and carried forward. Human query tokens from current frame interact with the human and scene memories and are decoded to update human pose parameters, yielding coherent scene contacts. 
  }
\label{fig:method}
\end{figure*}

Given a monocular RGB video $\{\set{I}_t\}_{t=1}^{T}$ of $T$ frames captured by a moving,
uncalibrated camera, our goal is to recover at each frame the camera
$\mat{C}_t=(\mat{K}_t,\mat{E}_t)$ with intrinsics $\mat{K}_t$ and extrinsics
$\mat{E}_t$, the accumulated scene surface $\scene_t$,
and the humans as posed \smplx{}~\citep{pavlakos2019expressive} meshes
$\set{M}_{i,t}=\operatorname{SMPLX}(\hparams_{i,t})$. Here $t$ indexes time,
$i$ indexes humans, and
$\hparams_{i,t}=\{\pose_{i,t},\trans_{i,t},\shape_{i,t}\}$ contains pose,
global translation and body shape. Resolving interactions requires temporal evidence, since bodies and scenes occlude each other.

Rather than reasoning about each frame in isolation, \method{} maintains an
explicit scene memory and a persistent human memory. We train \nspnet{} for any body-scene contact probes, which are combined with the gated memory of each
tracked human to refine the current body from both present and past interaction
evidence. The updated scene and human memories are carried causally to the next
frame.

\Cref{fig:method} gives an overview. We first describe the fast scene and human
initialisation (\cref{sec:method:init}), followed by \nspnet{} and the scene
memory (\cref{sec:method:scene}), the persistent human memory
(\cref{sec:method:state}), and their training (\cref{sec:method:training}).

\subsection{Fast and Robust Human-Scene Initialisation}
\label{sec:method:init}

Each frame begins with feed-forward estimates of the scene, camera, and
humans. These components run once per frame to provide fast and robust initial geometry and bodies before our memory modules accumulate and refine them.

\noindent\textbf{Scene initialisation.}
LingBot-Map~\citep{chen2026geometric} predicts a dense pointmap $\mat{X}_t$ and the camera
$(\mat{K}_t,\mat{E}_t)$ for every frame; the first camera defines the world frame. We inpaint the
humans out of the first frame only, with SAM2~\citep{ravi2024sam2} masks and
OmniEraser~\citep{wei2025omni}, start the stream from this human-free frame, and fit one metric
scale factor to it against MoGe-2~\citep{wang2025moge2} (Supp.~Mat.). Human
points, masked by SAM2, are removed from every pointmap; the remaining points of frame $t$ form
the scene observations $\set{O}_t$ for the memory bank.

\noindent\textbf{Human initialisation and tracking.}
NLF~\citep{sarandi2024nlf} provides an initial SMPL body for each detection and
WiLoR~\citep{potamias2025wilor} the finger articulation; each body is aligned to the
scene by the median depth ratio over its visible pixels. Detections are assigned to persistent
human slots by pelvis distance: an unmatched detection opens a new slot, and an undetected slot keeps
its last pelvis state until rematched (Supp.~Mat.).

\subsection{Neural Surface Probing with Spatiotemporal Memory Bank}
\label{sec:method:scene}
Human-scene contact reasoning requires geometry proximity information at centimetre accuracy and often on surfaces that the human occludes in the current observation. We hence introduce \nspnet{} that keeps the scene observations seen so far in an explicit memory bank $\bank_t$ and further allows probing the closest surface geometry for any body queries.

\noindent\textbf{Explicit geometry memory bank.}
The memory bank $\bank_t$ is a voxel hash with voxel resolution $h=2.5$\,cm. Each voxel stores history observations of this voxel, where each observation $o_i=(\vect{x}_i,\vect{n}_i,c_i,\vect{f}_i,t_i)$ consists of world-space point
$\vect{x}_i\in \mathbb{R}^3$, normal $\vect{n}_i\in \mathbb{R}^3$, the backbone confidence $c_i$, the acquisition time $t_i$ and attributes $\vect{f}_i$ that
describe how it was measured: source depth, viewing
angle, distance to the human-mask boundary, and cross-frame consistency.
Rather than averaging conflicting measurements into one surface point,
we retain up to eight observations in every voxel based on the confidence predicted by \lingbot{}. The observation with lowest confidence is removed when the voxel memory is full. Voxel assignment, stored attributes and head settings are in the Supp.~Mat.\

\noindent\textbf{Neural surface probe prediction.}
We formulate the read from this memory as query-based surface geometry probing prediction. For every query point $\vect{p}\in\mathbb{R}^3$, our \nspnet predicts its local closest surface point $\vect{p}^*$ and the corresponding surface normal $\vect{n}^*$ by cross attention with nearby observations stored in the memory bank. Stored observations carry errors from noisy depth and from imperfect human segmentation, so we introduce a \textit{keep head} $\phi_{\mathrm{keep}}$ to predict whether an observation should be used for probe prediction and a \textit{read head} $\phi_p$ to predict the actual probe information: $(\vect{p}^*, \vect{n}^*, c)=\phi_p(\bank_t, \vect{p})$.\looseness=-1

\emph{Keep head.}
Depth errors produce stored samples with inconsistent positions or normals, and
imperfect human segmentation can leave body points in the scene memory, exactly at the boundaries where contacts occur. Because
no single threshold removes these errors reliably, we use a learned network $\phi_{\mathrm{keep}}$ to predict the reliability for every stored observation. Let $i$ denote the index of an observation $o_i$, we gather up to eight nearest observations $\set{N}_i$ within $10$\,cm of it in the bank and compute
\begin{equation}
  \label{eq:keep}
  k_i
  = \sigma\!\left(
      \phi_{\mathrm{keep}}(\vect{x}_i,\vect{f}_i,
      \{\vect{x}_j-\vect{x}_i,\vect{f}_j\}_{j\in\set{N}_i})
    \right).
\end{equation}
Here $\phi_{\mathrm{keep}}$ is an attention-based neighbourhood encoder, and
$\sigma$ is the logistic sigmoid. The confidence $c_i$ is not given to this head, so that it predicts reliability from local geometric features instead of the potentially wrong \lingbot{} confidence. 
We accept samples with predicted $k_i>0.85$.

The current frame can also contradict a stored sample. We project each sample into frame
$t$ and compare its depth $z_o$ with the depth observed at that pixel; if the observed surface lies
behind the sample by more than $\max(5\text{ cm},0.03z_o)$, the ray has passed through the sample's
position, so it cannot lie on a surface. Such samples are marked \emph{seen through} and excluded
from subsequent reads.

\emph{Read head.}
Given a query $\vect{p}$, the read head $\phi_p$ gathers the kept observations around it and
predicts the surface probe $\vect{p}^*, \vect{n}^*$ as a bounded correction to a geometric anchor:
$\vect{p}$ is projected onto the local plane of its nearest observations, giving the anchor
$\vect{a}$ and its normal $\vect{n}_a$, and cross attention from the anchor to the observations
predicts a position correction $\boldsymbol{\delta}$, a normal correction $\boldsymbol{\delta}_n$
and a confidence logit $c$. The
correction is added back to the anchor, scaled by a learned gate $\gamma$ that starts at zero:
\begin{equation}
  \label{eq:read}
  \begin{aligned}
    \vect{p}^{*}
      &= \vect{a}+\tanh(\gamma)\,\sigma(c)\,\boldsymbol{\delta},\\
    \vect{n}^{*}
      &= \operatorname{normalize}\!\left(
           \vect{n}_a+\tanh(\gamma)\,\sigma(c)\,
           \boldsymbol{\delta}_n
         \right)
  \end{aligned}
\end{equation}

Body queries through the read head provide the local human--scene relations used by the refiner. The observations accepted by the keep head also give the reconstructed scene, exported as a filtered point cloud, which we mesh with Poisson surface reconstruction for display.%

\begin{figure*}[th]
\centering
\includegraphics[width=\linewidth]{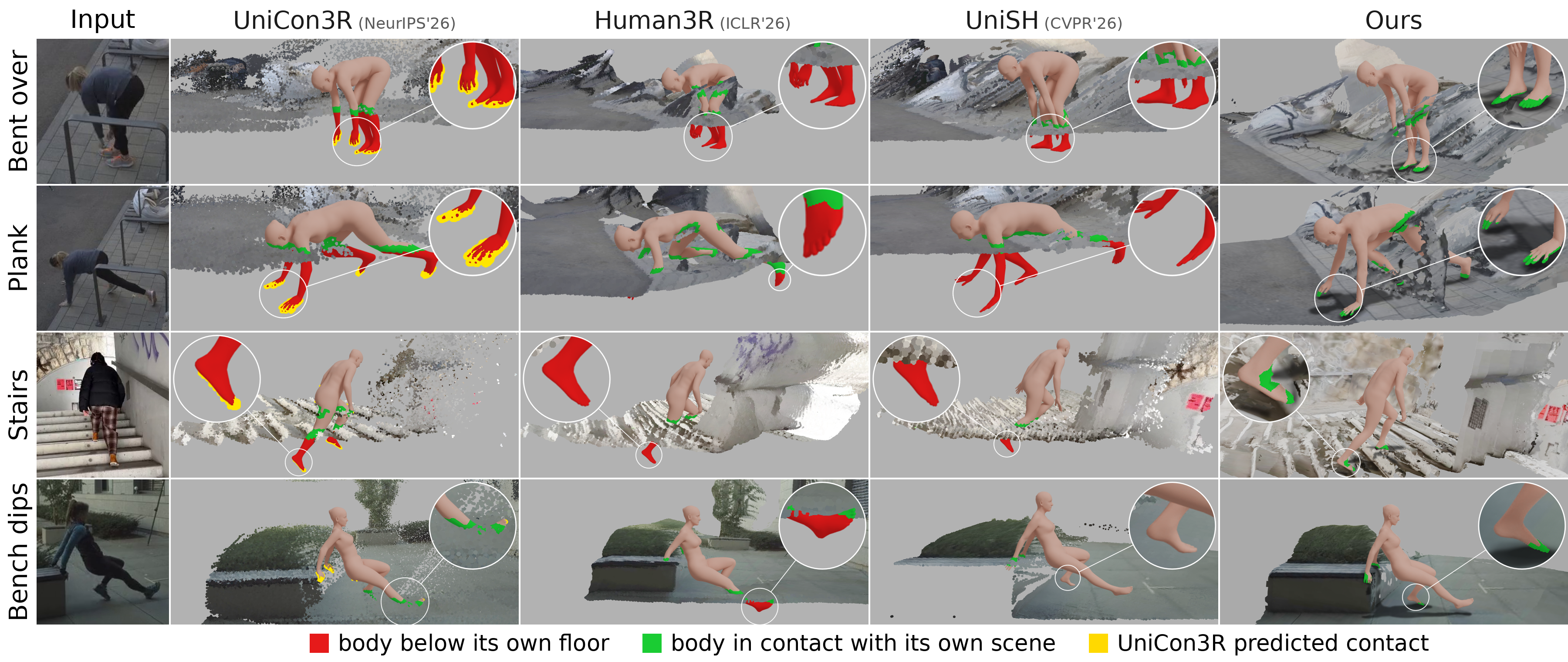}
\vspace{-2mm}
 \caption{\textbf{Qualitative comparison.} Each method is shown with its own reconstructed scene. Baseline bodies often sink into or float above the recovered surfaces, whereas our \method{} accurately places the body in contact for diverse scene geometry and interaction types. The input videos and the \unicon{} results are taken from its project page~\citep{sur2026unicon3rcontactaware3dhumanscene}.
  }
\label{fig:baselines}
\end{figure*}
\subsection{Temporal Human Memory Token}
\label{sec:method:state}
Spatial memory preserves earlier surfaces, but per-frame estimates can forget articulation or contact resolved before occlusion, blur, or truncation. We thus add temporal attention that retains history while adapting to new interactions.

Inspired by CUT3R~\citep{wang2025continuous}, which reads and updates a persistent token each frame, we maintain such a token $\mat{M}^H$ for each tracked human and refine the pose from it and the current frame. TTT3R~\citep{chen2026ttt3r} mitigates catastrophic forgetting with confidence-based gating, but geometric confidence cannot distinguish missing evidence from genuine pose or contact changes. We instead learn a content-dependent, element-wise gate from the memory and current interaction tokens.

Specifically, each tracked human carries a persistent memory token $\hmem\in\real{32\times384}$, initialised from a shared learned template $\hmem_{\mathrm{init}}$ which is optimised jointly with other network modules. Intuitively, this memory token learns a compact summary of the human's previous scene-conditioned refinement evidence. 
For each tracked human $i$, our temporal attention module takes the current \graft probe
features $\mat{F}^{P}_{i,t}$ and the carried memory token $\hmem_{i,t-1}$ as input. It performs a series of cross attention between the probe feature and memory token and 
returns memory-conditioned token features, which are decoded by the frozen \graft decoder, and an updated memory $\hmem_{i,t}$ (temporal memory in \cref{fig:method}).

\noindent\textbf{Cross attention between HSI probe and memory token.}
The initially estimated human body defines the probe set 
$\probeset=\{\vect{p}_r\}$ which are used to query \nspnet $\phi_p$ to obtain their 
closest scene correspondence: $(\vect{p}^{*}_r,\vect{n}^{*}_r,c_r)=\phi_p({\bank_t}, \vect{p}_r)$. These are aggregated into the probe feature $\mat{F}^P$, which self-attends and cross-attends to local image features. 

Memory token and HSI probe features exchange information through cross attention at each layer $\ell\in\set{L}$, with linear projections between the token and memory widths. The memory readout and the memory update are modulated by learned gates $\vect{g}^{\ell}$ and $\mat{z}^\ell$:
\begin{equation}
    \label{eq:state-read}
    \begin{aligned}
        \mat{F}^{\ell} &= \mat{F}^{\ell-1} + \vect{g}^{\ell}\odot
            \operatorname{Attn}\big(\mat{F}^{\ell-1}, \mat{M}^{\ell-1}\big)\\
        \mat{M}^{\ell} &= (1-\mat{z}^{\ell})\odot \mat{M}^{\ell-1}
            + \mat{z}^{\ell}\odot \operatorname{LN}\big(\operatorname{Attn}(\mat{M}^{\ell-1}, \mat{F}^{\ell-1})\big)
    \end{aligned}
\end{equation}
here $\operatorname{Attn}(\cdot, \cdot)$ denotes cross attention with the first element as query and second element as key and value. The learned per-channel gate
$\vect{g}^{\ell}$ controls how much the temporal residual should be added to the human
tokens. We initialise $\vect{g}^{\ell}=\vect{0}$, so the temporal branch starts
as an exact no-op and preserves the behaviour of the pretrained frame-wise
refiner. Similarly, the learned element-wise gate $\vect{z}^\ell$ controls how much the persistent memory is replaced by the layer-normalised ($\operatorname{LN}$) current frame information. We ablate this gate in \cref{sec:exp:ablations}.%

After the cross attention layer, the frozen \graft heads decode the updated
tokens into residual human parameters which refines the body parameters $\Theta_{i, t}$.

\subsection{Training With Mixed Data}
\label{sec:method:training}

Video with accurate bodies, scenes and contacts is limited, whereas scene datasets are more readily available. We therefore
train the human memory module and \nspnet separately, using the supervision suited to each component. We keep the pretrained \graft human transformer and decoder frozen in both training stages, as indicated in \cref{fig:method}.

\noindent\textbf{Training the persistent human memory.}
We train only the memory initialisation $\mat{M}^H_\text{init}$, cross attention layers and gating parameters. Training samples combine single-frame human--scene interaction examples with real and
synthetic video (\cref{sec:exp:setup}). 
During this stage, the refiner queries the scene points provided by each training sample rather than the learned spatial memory. Losses are applied to the intermediate predictions of the three refinement iterations in each frame and averaged over the clip. The objective supervises the body reconstruction and its relation to the scene and penalises penetration (loss terms in the Supp.~Mat.).

\noindent\textbf{Training \nspnet.}
We train the keep and read heads $\phi_{\mathrm{keep}}, \phi_p$ with direct geometric supervision, without
the human refiner in the loop. Videos with ground-truth geometry are processed by the same
streaming geometry and segmentation models used at inference, aligned to the ground-truth
scene, and cached.  
The read head is supervised by position, normal and confidence losses, and the keep head by a binary loss on whether the observation lies on the ground-truth scene. An agreement term further requires the predictions for adjacent frames to agree (details in the Supp.~Mat.).

\section{The \hsihard{} benchmark}
\label{sec:benchmark}
Evaluating video-based human--scene reconstruction requires video with accurate 3D ground truth
for both the humans and the scene. Existing benchmarks provide only part of
this (\cref{tab:datasets}). The quantitative split of \prox \citep{hassan2019resolving} offers motion-capture ground
truth for single frames only, and \rich \citep{huang2022capturing}
captures limited interaction, largely on flat floors; both use static cameras.
\trumans{} \citep{jiang2024truman} renders captured motion in furnished scenes from moving
cameras, but chooses viewpoints that keep the body visible. None of them controls occlusion or truncation, although humans are often occluded during contact, especially with a moving camera.
We therefore construct \hsihard, an evaluation set whose ground
truth is exact by construction (\cref{fig:hsihard_frames}).
\begin{table}[t]
\centering
\caption{\textbf{Evaluation data for human--scene interaction.} Ground truth scene and contact
  annotation quality is graded from \qstar{} to \qstar\qstar\qstar{}, 
  the contact quality is measured in Supp.~Mat. -- means not provided. 
  \hsihard{} is the only set that pairs a
  moving camera and exact scene and contact with controlled occlusion and truncation.}
\label{tab:datasets}
\footnotesize%
\setlength{\tabcolsep}{2pt}%
\begin{tabularx}{\linewidth}{@{}l >{\hsize=0.80\hsize\centering\arraybackslash}X >{\hsize=0.95\hsize\centering\arraybackslash}X >{\hsize=1.10\hsize\centering\arraybackslash}X >{\hsize=1.25\hsize\centering\arraybackslash}X >{\hsize=0.95\hsize\centering\arraybackslash}X >{\hsize=0.95\hsize\centering\arraybackslash}X@{}}
\toprule
 & \scriptsize Video & \scriptsize\begin{tabular}[b]{@{}c@{}}Moving\\camera\end{tabular} & \scriptsize\begin{tabular}[b]{@{}c@{}}Furnished\\scenes\end{tabular} & \scriptsize\begin{tabular}[b]{@{}c@{}}Controlled\\occ./trunc.\end{tabular} & \scriptsize\begin{tabular}[b]{@{}c@{}}Scene\\GT\end{tabular} & \scriptsize\begin{tabular}[b]{@{}c@{}}Contact\\GT\end{tabular} \\
\midrule
\threedpw{} & \cmark & \cmark & \xmark & \xmark & -- & -- \\
\prox{}     & \xmark & \xmark & \cmark & \xmark & \qstar\qstar\qstar & \qstar\qstar\qstar \\
\rich{}     & \cmark & \xmark & \xmark & \xmark & \qstar\qstar\qstar & \qstar\qstar\qstar \\
\egobody{}  & \cmark & \cmark & \cmark & \xmark & \qstar\qstar & \qstar \\
\sloper{}   & \cmark & \cmark & \xmark & \xmark & \qstar & \qstar \\
\trumans{}  & \cmark & \cmark & \cmark & \xmark & \qstar\qstar\qstar & \qstar\qstar \\
\midrule
\rowcolor{black!6}\hsihard{} (Ours) & \cmark & \cmark & \cmark & \cmark & \qstar\qstar\qstar & \qstar\qstar\qstar \\
\bottomrule
\end{tabularx}
\end{table}

\noindent\textbf{Construction.}
We start from real captured human--scene interaction in \circledata
\citep{araujo2023circlecapturerichcontextual} and \chairsdata
\citep{jiang2023fullbodyarticulatedhumanobjectinteraction}. \circledata{} is captured in
its own scenes, which we render directly. For \chairsdata, we place each
human--chair interaction into a building-scale indoor scan~\citep{ramakrishnan2021hm3d}, so that the captured
motion unfolds inside a complete, furnished scene. We render every sequence, obtaining per-frame
depth and segmentation, and use them to condition a video world model \citep{nvidia2026cosmos3omnimodalworld,minimax2026h3}
that synthesises a photorealistic video of the interaction. The underlying human meshes, scene geometry, cameras, and contact
annotations are exact by construction. The synthesised videos stay aligned with this geometry, as off-the-shelf depth and 2D keypoint
estimators reach errors on them close to those on real \rich{} footage (depth AbsRel 0.038 vs.\ 0.030, keypoint error 1.7\% vs.\ 1.3\% of body size; Supp.~Mat.).

\providecommand{\hsifigdir}{.}
\begin{figure*}[t]
\centering
\begingroup
\setlength{\tabcolsep}{0pt}%
\newlength{\hsigap}\setlength{\hsigap}{1.2pt}%
\newlength{\hsiw}\setlength{\hsiw}{\dimexpr(\linewidth-5\hsigap)/6\relax}%
\newlength{\hsifgap}\setlength{\hsifgap}{3pt}%
\newlength{\hsifm}\setlength{\hsifm}{4.6pt}%
\newlength{\hsisw}\setlength{\hsisw}{\dimexpr(\linewidth-6\hsifgap)/5\relax}%
\newlength{\hsih}\setlength{\hsih}{0.55\hsisw}%
\newlength{\hsiph}\setlength{\hsiph}{0.94\hsiw}%
\newcommand{\hsiseq}[3]{%
  \begin{scope}[shift={(\hsifgap+#1*\hsisw+#1*\hsifgap,-\hsifm)}]
    \begin{scope}
      \clip (0,0) rectangle (\hsisw,-\hsih);
      \node[anchor=north west,inner sep=0] at (0,0) {#2};%
    \end{scope}
    \fill[black,fill opacity=0.55] (0,-\hsih) rectangle (\hsisw,-\hsih+9.5pt);
    \node[anchor=south west,inner sep=1.6pt,text=white,font=\sffamily\scriptsize,text height=1.6ex,text depth=0.35ex] at (0,-\hsih) {#3};
  \end{scope}}%
\newcommand{\hsipanel}[3]{%
  \pgfmathtruncatemacro{\hsicol}{mod(#1,6)}\pgfmathtruncatemacro{\hsirow}{div(#1,6)}%
  \begin{scope}[shift={(\hsicol*\hsiw+\hsicol*\hsigap,-\hsih-2\hsifm-2\hsigap-\hsirow*\hsiph-\hsirow*\hsigap)}]
    \begin{scope}
      \clip (0,0) rectangle (\hsiw,-\hsiph);
      \node[anchor=north west,inner sep=0] at (0,0.08\hsiw) {#2};
    \end{scope}
    \fill[black,fill opacity=0.55] (0,-\hsiph) rectangle (\hsiw,-\hsiph+9.5pt);
    \node[anchor=south west,inner sep=1.6pt,text=white,font=\sffamily\scriptsize,text height=1.6ex,text depth=0.35ex] at (0,-\hsiph) {#3};
  \end{scope}}%
\begin{tikzpicture}[x=1pt,y=1pt]
  \fill[black] (0,0) rectangle (\linewidth,-\hsih-2\hsifm);%
  \foreach \hsik in {0,...,63} {%
    \fill[white,rounded corners=0.4pt] ({\linewidth/64*(\hsik+0.5)-1.4pt},-1.3pt) rectangle ++(2.8pt,-2pt);
    \fill[white,rounded corners=0.4pt] ({\linewidth/64*(\hsik+0.5)-1.4pt},-\hsih-\hsifm-1.3pt) rectangle ++(2.8pt,-2pt);}
  \hsiseq{0}{\includegraphics[width=\hsisw,height=0.55\hsisw]{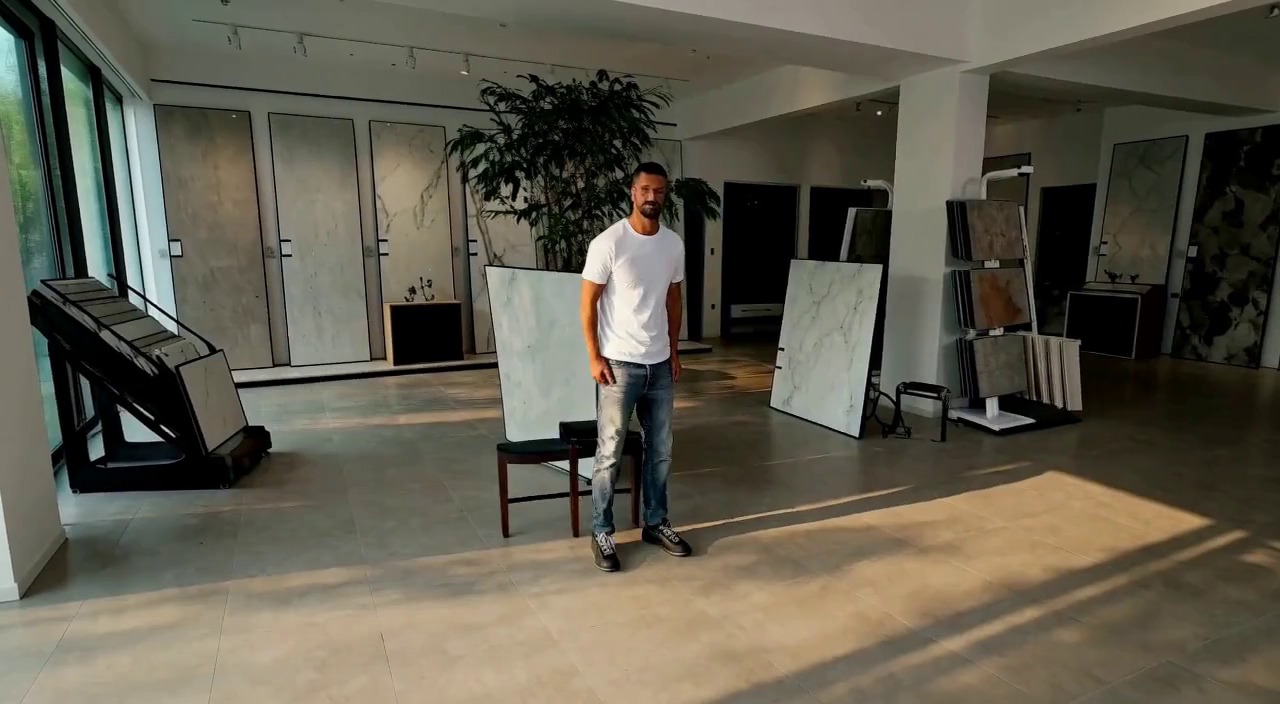}}{standing}%
  \hsiseq{1}{\includegraphics[width=\hsisw,height=0.55\hsisw]{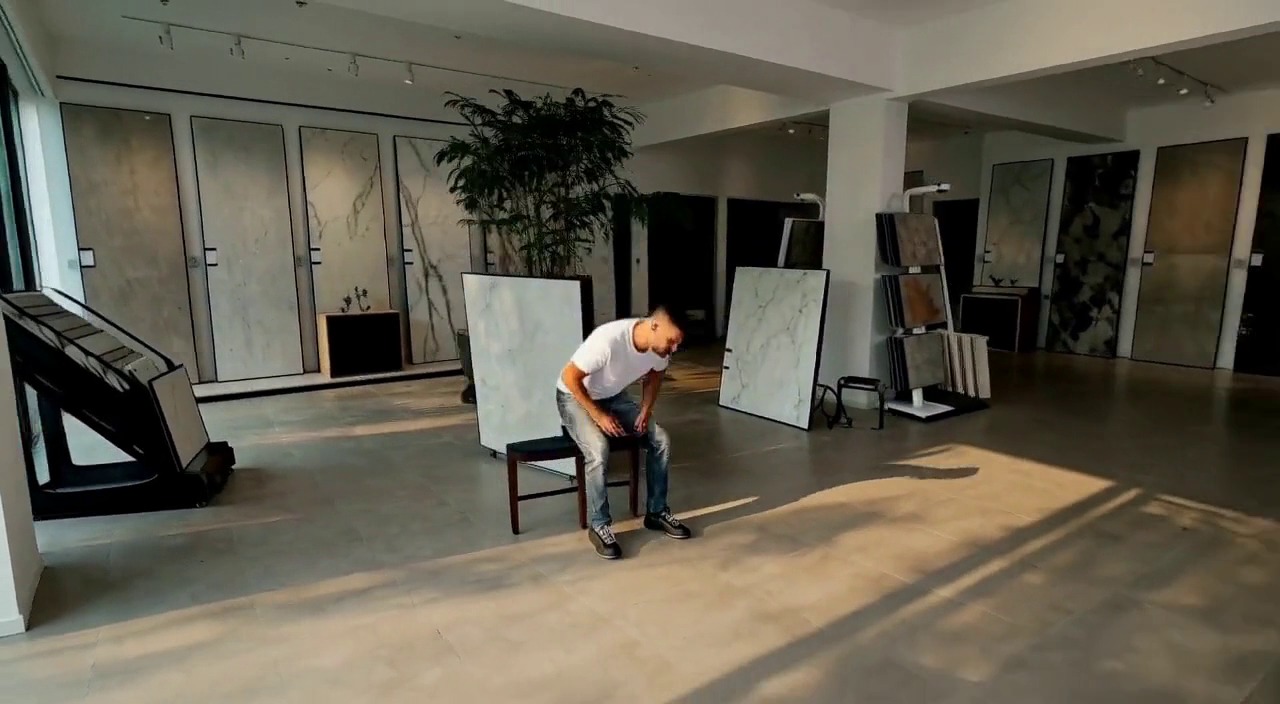}}{sitting down}%
  \hsiseq{2}{\includegraphics[width=\hsisw,height=0.55\hsisw]{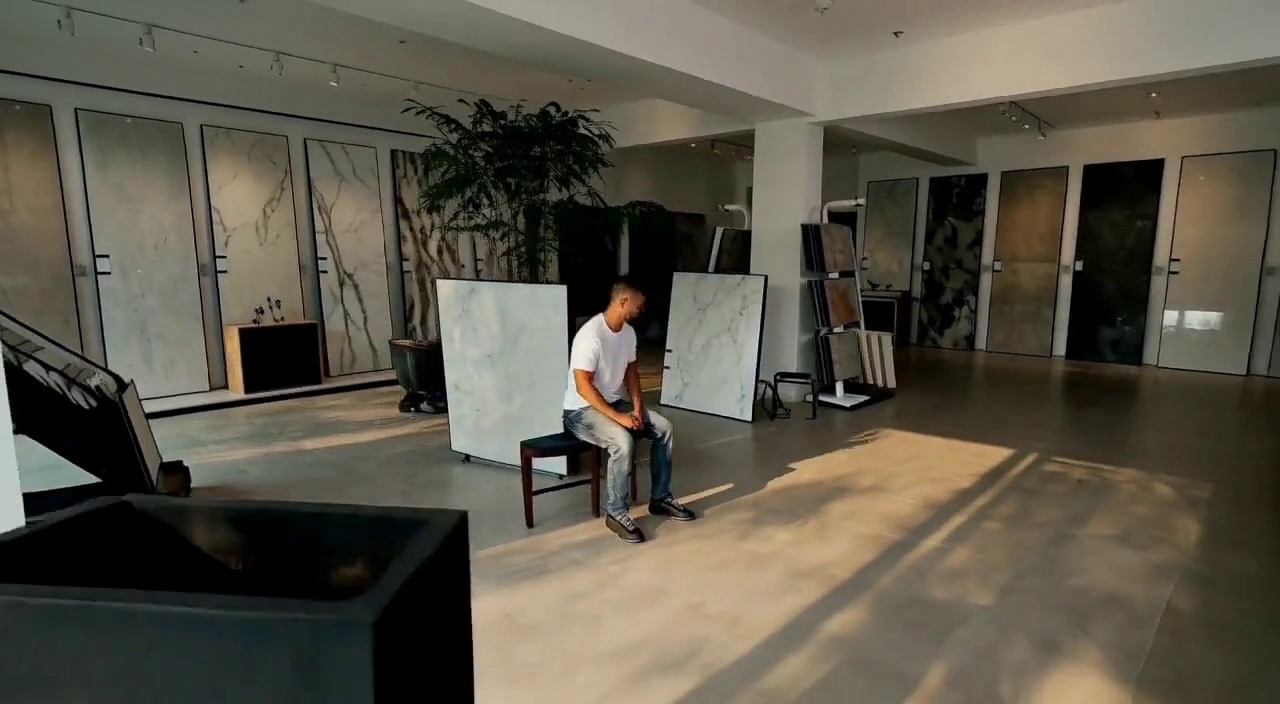}}{seated}%
  \hsiseq{3}{\includegraphics[width=\hsisw,height=0.55\hsisw]{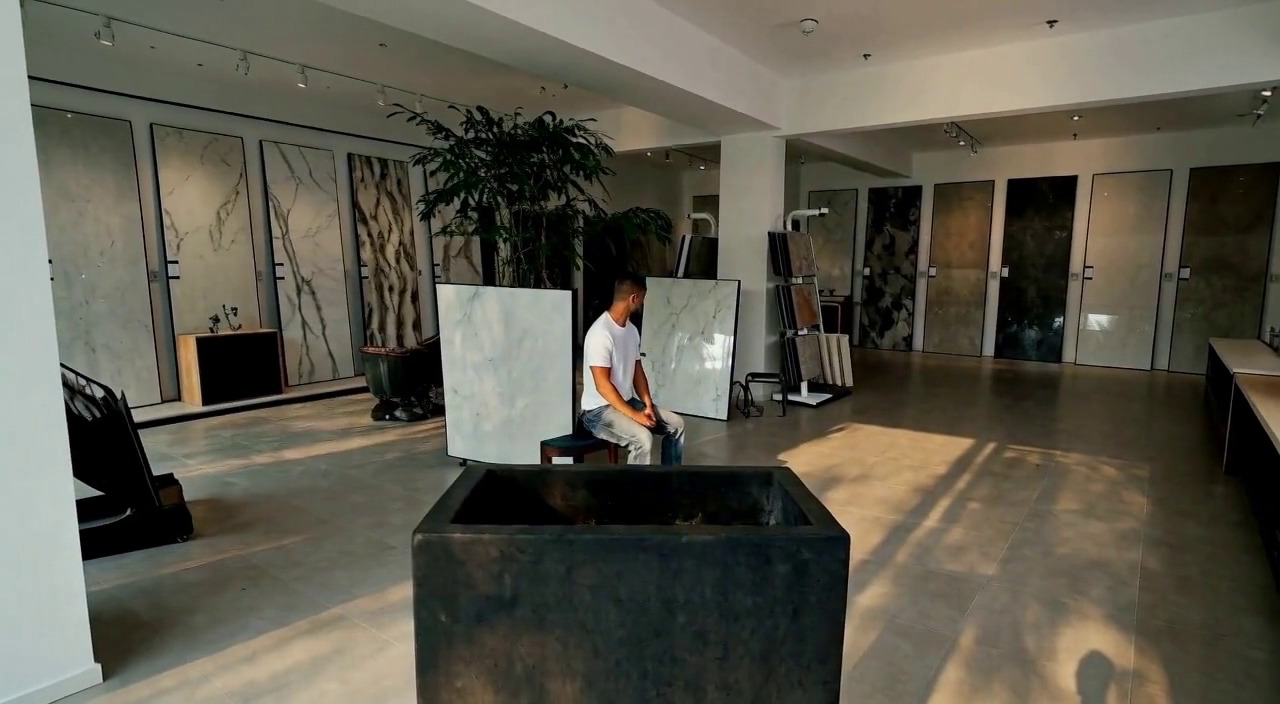}}{occluded}%
  \hsiseq{4}{\includegraphics[width=\hsisw,height=0.55\hsisw]{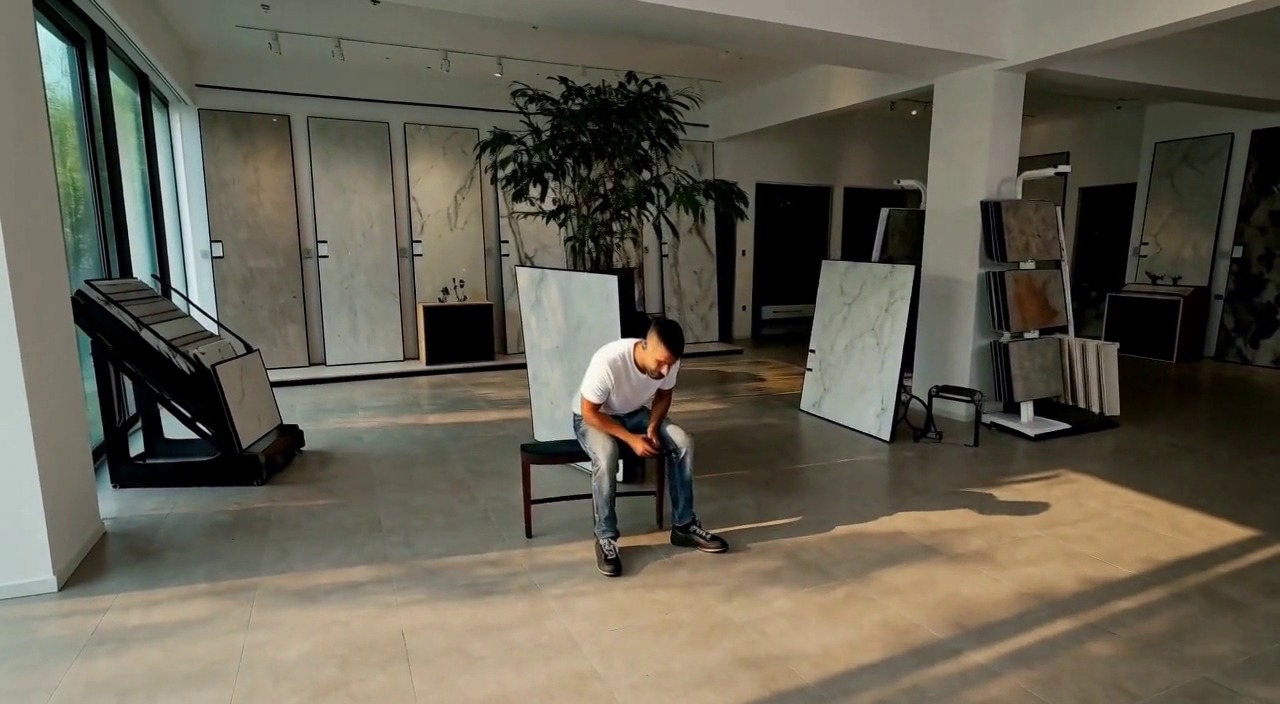}}{leaning forward}%
  \hsipanel{0}{\includegraphics[width=\hsiw,height=\hsiw]{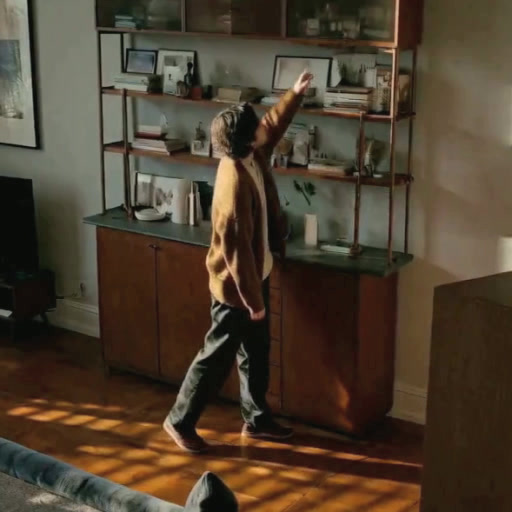}}{reaching to a shelf}%
  \hsipanel{1}{\includegraphics[width=\hsiw,height=\hsiw]{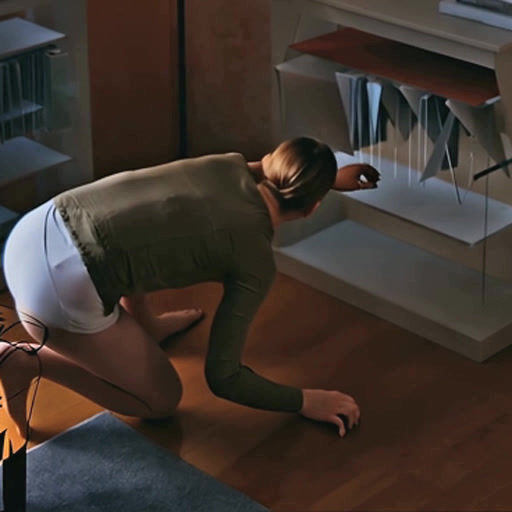}}{crawling on the floor}%
  \hsipanel{2}{\includegraphics[width=\hsiw,height=\hsiw]{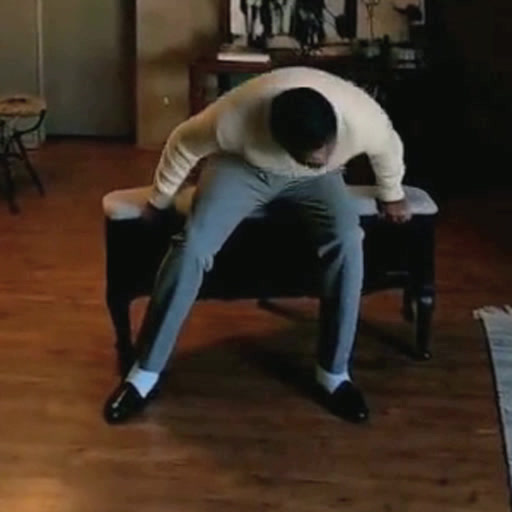}}{bracing over a bench}%
  \hsipanel{3}{\includegraphics[width=\hsiw,height=\hsiw]{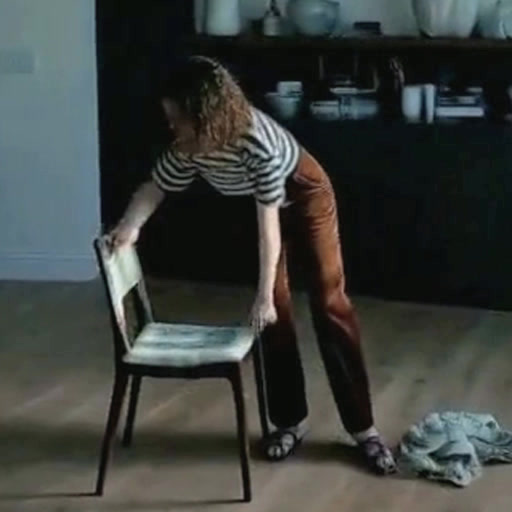}}{gripping a chair}%
  \hsipanel{4}{\includegraphics[width=\hsiw,height=\hsiw]{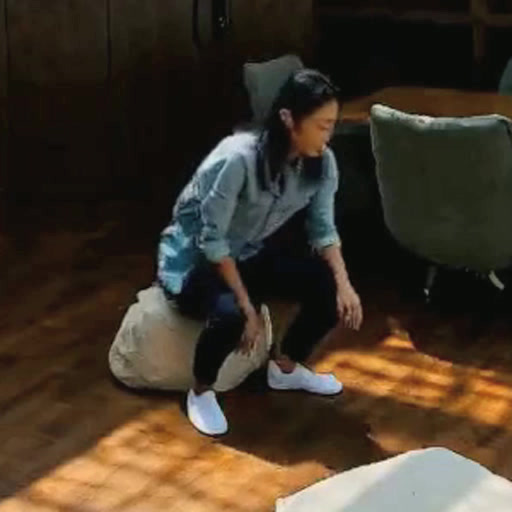}}{squatting onto a pouf}%
  \hsipanel{5}{\includegraphics[width=\hsiw,height=\hsiw]{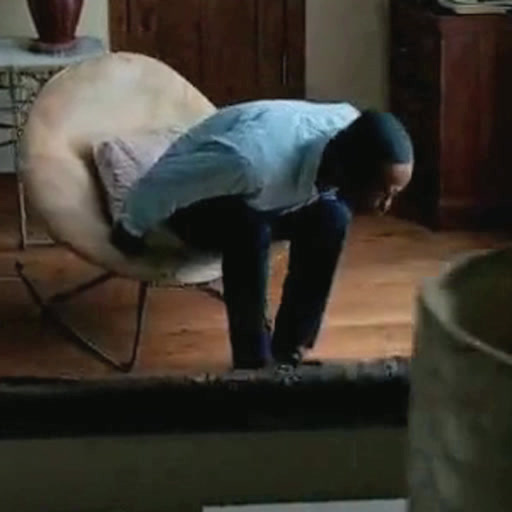}}{bending into a papasan}%
  \hsipanel{6}{\includegraphics[width=\hsiw,height=\hsiw]{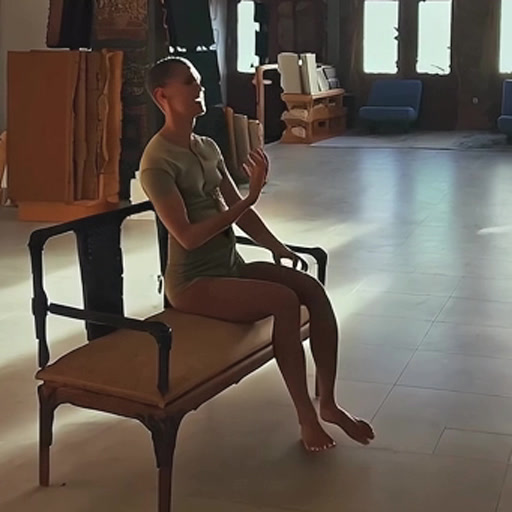}}{leaning back on a bench}%
  \hsipanel{7}{\includegraphics[width=\hsiw,height=\hsiw]{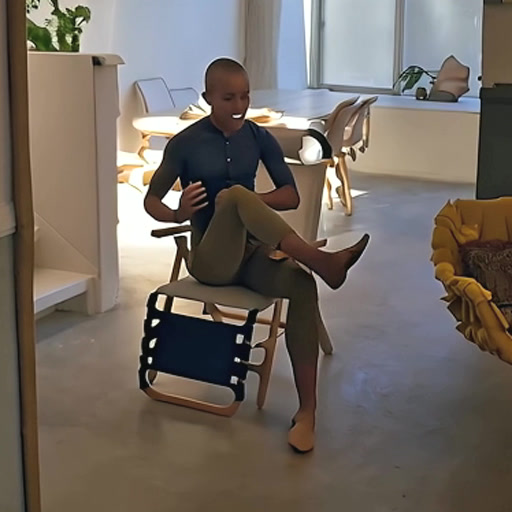}}{lifting a leg on a chair}%
  \hsipanel{8}{\includegraphics[width=\hsiw,height=\hsiw]{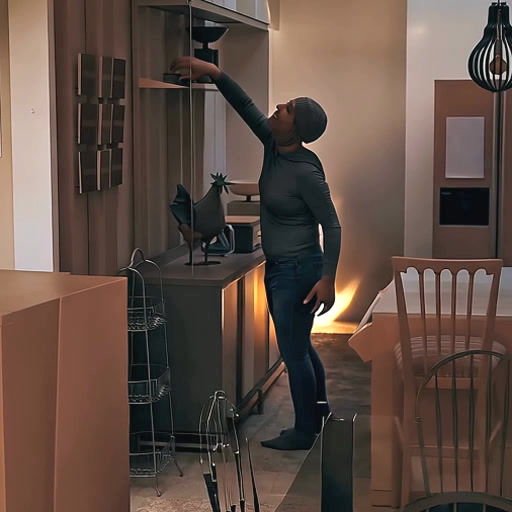}}{reaching up high}%
  \hsipanel{9}{\includegraphics[width=\hsiw,height=\hsiw]{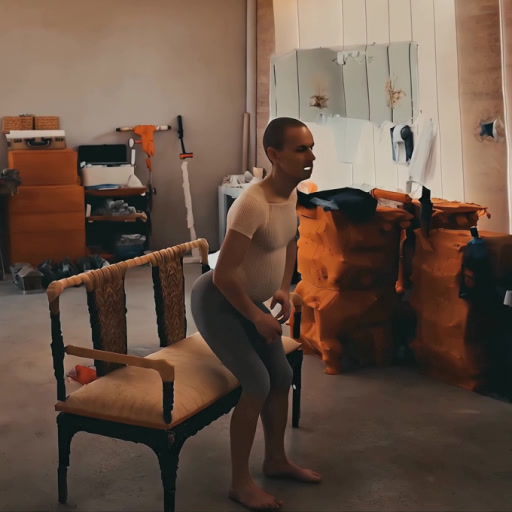}}{lowering onto a bench}%
  \hsipanel{10}{\includegraphics[width=\hsiw,height=\hsiw]{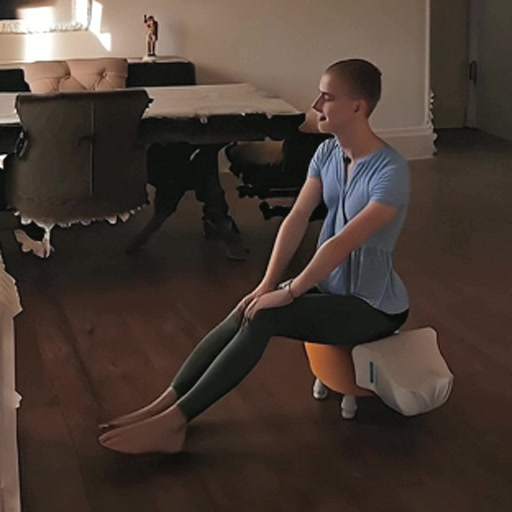}}{sitting on a low stool}%
  \hsipanel{11}{\includegraphics[width=\hsiw,height=\hsiw]{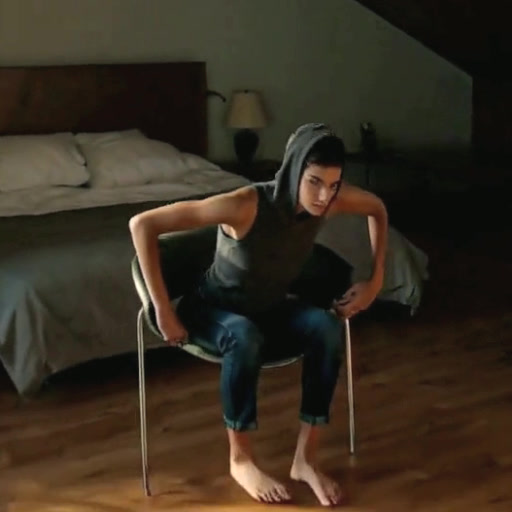}}{pushing up from a chair}%
\end{tikzpicture}%
\endgroup
\vspace{-2mm}
\caption{\textbf{Videos and interactions in \hsihard.} \emph{Top:} one clip over time: the camera orbits the human and a static planter comes between them. \emph{Bottom:} crops from twelve other clips. The videos follow the rendered
geometry, so body, scene and contact are known exactly.}
\label{fig:hsihard_frames}
\end{figure*}
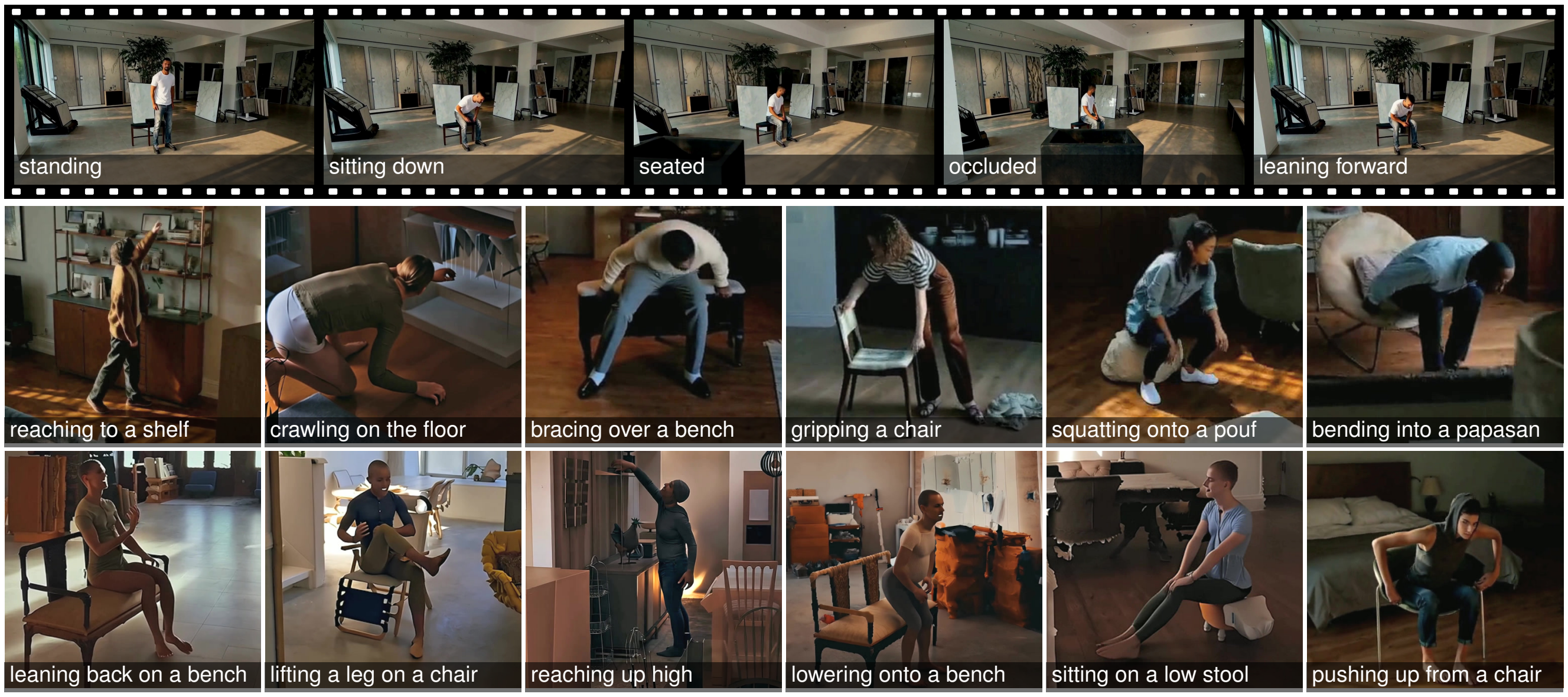
\noindent\textbf{Controlled difficulty.}
Rendering gives full control over the camera. We move it through the scene, insert occluders
between the camera and the human, and reframe the view so the human leaves the image, producing
varying levels of occlusion and truncation. \hsihard comprises 239 clips:
20 clean, 188 with occlusion and 31 with truncation.

\section{Experiments}
\label{sec:exp}

\subsection{Setup}
\label{sec:exp:setup}
\begin{table*}[t]
\centering
\caption{\textbf{Comparison on \hsihard{} and \rich{}~\cite{huang2022capturing}.} \method{} leads on contact,
  pose and world-frame error. Errors in mm, Accel in mm/frame$^2$. Best in bold, second
  underlined. $^{\dagger}$Body pose from an off-the-shelf video estimator, not scene-conditioned. $^{\ddagger}$Camera frame.}
\label{tab:main}
\footnotesize
\setlength{\tabcolsep}{2pt}
\begin{tabular*}{\textwidth}{@{\extracolsep{\fill}} l cccccc cccccc @{}}  
\toprule
 & \multicolumn{6}{c}{\hsihard} & \multicolumn{6}{c}{\rich} \\
\cmidrule(lr){2-7}\cmidrule(lr){8-13}
Method & \contactf $\uparrow$ & P & R & \pampjpe $\downarrow$ & \wampjpe $\downarrow$ & Accel $\downarrow$
       & \contactf $\uparrow$ & P & R & \pampjpe $\downarrow$ & \wampjpe $\downarrow$ & Accel $\downarrow$ \\
\midrule
\graftfw~\venue{ECCV'26} & \underline{0.2860} & \underline{0.326} & 0.255 & \underline{64.27} & 203.6\rlap{$^{\ddagger}$} & 26.6
                             & \underline{0.5773} & \underline{0.544} & \textbf{0.614} & \underline{36.72} & \underline{79.2} & 16.3 \\
\midrule
\humanthreer~\venue{ICLR'26} & 0.2201 & 0.156 & \underline{0.371} & 80.23 & \underline{132.3} & 17.0
                             & 0.2331 & 0.155 & 0.469 & 46.59 & 112.9 & 18.6 \\
\unish~\venue{CVPR'26} & 0.2382 & 0.277 & 0.209 & 76.60 & 188.2 & 19.7
                             & 0.3254 & 0.300 & 0.355 & 65.74 & 106.3 & 17.3 \\
\joshthreer$^{\dagger}$~\venue{ICLR'26} & 0.0930 & 0.067 & 0.150 & 75.39 & 177.7 & \textbf{7.6}
                             & 0.1098 & 0.072 & 0.226 & 75.78 & 212.5 & \textbf{6.9} \\
\midrule
\method{} (Ours)       & \textbf{0.4172} & \textbf{0.409} & \textbf{0.426} & \textbf{55.41} & \textbf{105.7} & \underline{9.5}
                             & \textbf{0.6049} & \textbf{0.599} & \underline{0.611} & \textbf{33.76} & \textbf{72.9} & \underline{10.1} \\
\bottomrule
\end{tabular*}
\end{table*}

\noindent\textbf{Benchmarks.}
We evaluate on \hsihard{} (\cref{sec:benchmark}), 239 clips with exact ground truth
under occlusion, truncation and camera motion, and on \rich{} \citep{huang2022capturing},
158 static-camera streams of real footage with scanned scenes and fitted \smplx{} bodies.

\noindent\textbf{Baselines.} We compare our method against single-frame based GRAFT \cite{ym2026graft} as well as RGB video based methods \humanthreer{}~\cite{chen2025human3r}, \unish{}~\cite{li2026unish}, and \joshthreer{} \citep{liu2025joint}. 
\new{We compare with \unicon{}
\citep{sur2026unicon3rcontactaware3dhumanscene} qualitatively on the clips of its project page (\cref{fig:baselines}), as its code was not available at the time of writing.} We additionally compare with \embod{} \citep{wang2026embodmocap} which reconstructs human-scene interaction from two RGB-D videos. See Supp.~Mat. for details on the baseline setups.

\noindent\textbf{Training data.}
The \state{} trains on a mixture of single-frame human--scene interaction
samples from InHabit \citep{inhabit2026}, real video from the train split of
\rich{} \citep{huang2022capturing} and \mamma{} \citep{cuevas2026mamma}, and
synthetic video from \bedlamtwo{} \citep{tesch2025bedlam2}. \nspnet{} trains on video with ground-truth geometry from
\bedlamtwo{}, \rich{}-train, \mamma{} and ARKitScenes~\citep{dehghan2021arkitscenes}.

\noindent\textbf{Inference.} \method{} runs three refiner iterations and is causal: \nspnet{} reads no memory of future frames. 

\noindent\textbf{Metrics.}
Our primary metric is \contactf{}, with the per-vertex contact criterion
of prior work \citep{ym2025physic,ym2026graft} at a threshold of 4\,cm.
Pose accuracy is \pampjpe{} in mm. We also report \wampjpe{}~\citep{wham:cvpr:2024}: the joint error in
the world frame after one similarity alignment per window of 100 frames, which measures
how consistently a method places the body in the scene over time.
Temporal stability is the acceleration error of the root-relative body
joints, in mm/frame$^2$ at 30\,fps.

\subsection{Comparison with monocular baselines}
\label{sec:exp:main}
\Cref{tab:main} reports the comparison on \hsihard{} and \rich{}~\cite{huang2022capturing}. \method{} achieves the
highest \contactf{} on both benchmarks, together with the lowest pose and world-frame errors. Against the video
methods, it raises precision and recall at once: \humanthreer{} is in contact too broadly and reaches high recall only
at low precision, and \unish{} is more balanced but stays at little more than half of our \contactf{}. Against the
frame-based \graftfw{}, \method{} improves precision and recall on \hsihard{} and precision at similar recall on
\rich{}, and reduces the acceleration error by more than half on \hsihard{} and by more than a third on \rich{}.
It is also about 20 times faster on moving-camera video, at 0.41\,s per frame on one NVIDIA H100 against 8.1\,s for \graft{}, which inpaints
every frame. Only \joshthreer{} has a lower acceleration error, and that smoothness does not come from reasoning about
interaction: its body motion comes from an off-the-shelf video human estimator, placed in the scene by one
global alignment. Its smooth bodies do not meet the scene, with the lowest \contactf{} on both benchmarks
and the largest world-frame error on \rich{}.

\begin{figure}[t]
  \centering
  \includegraphics[width=\linewidth]{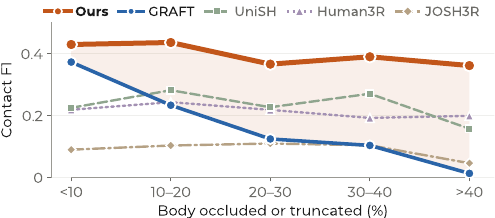}
  \caption{\textbf{Contact F1 under occlusion and truncation.} Frames in \hsihard{} are grouped by the fraction of ground-truth body being occluded or truncated. As body occlusion increases, the image-based GRAFT degrades sharply, and the video methods stay consistently below ours. 
  }
  \label{fig:occlusion}
\end{figure}

The performance in our \hsihard{} in general degrades compared to \rich{}, demonstrating the valuable addition of our dataset as a benchmark for more challenging daily videos. Our gain over \graftfw{} is 5\% on \rich{}, where humans are mostly unoccluded, and 46\% on \hsihard{}. \Cref{fig:occlusion} breaks the performance down by occlusion: our method stays above every baseline, and the image-based \graft{} degrades most. 

We show examples in \Cref{fig:baselines}. The baseline methods produce artefacts like penetration and floating while our method faithfully recovers the human pose and scene contacts. 

\subsection{Comparison with two-view method}
\label{sec:exp:pseudo}
Notably, although \method{} uses only monocular RGB, it produces higher-quality pseudo-labels than the two-view RGB-D-based \embod{}~\citep{wang2026embodmocap}. A direct benchmark comparison is impractical because \embod{} requires synchronised two-view RGB-D input and costly offline optimisation. We therefore compare their label quality by training \graft{} on the same 210 \embod{} videos using either the released \embod{} labels or \method{} pseudo-labels, with identical settings. On \prox{} and \rich{}, our pseudo-labels yield higher \contactf{} and lower \pampjpe{} (\cref{tab:embod}).

\begin{table}[t]
\centering
\caption{\textbf{Pseudo-label quality.} \graft{} trained from scratch on the \embod{} videos,
with either the released labels or \method{} pseudo-labels of the same videos, evaluated on \prox{} and \rich{} using \contactf{} (F1) and \pampjpe{} (PA, mm). Our monocular based method produces better pseudo-labels than two-view RGB-D method \embod{}.}
\label{tab:embod}
\footnotesize
\setlength{\tabcolsep}{2.6pt}%
\begin{tabular}{lccccccc}
\toprule
 & \multicolumn{3}{c}{Capture} & \multicolumn{2}{c}{\prox} & \multicolumn{2}{c}{\rich} \\
\cmidrule(lr){2-4}\cmidrule(lr){5-6}\cmidrule(lr){7-8}
Training labels & Mono & \begin{tabular}[b]{@{}c@{}}RGB\\only\end{tabular} & \begin{tabular}[b]{@{}c@{}}Feed-\\forward\end{tabular} & F1 $\uparrow$ & PA $\downarrow$ & F1 $\uparrow$ & PA $\downarrow$ \\
\midrule
\begin{tabular}[c]{@{}l@{}}\embod{}\\[-3pt]\venue{CVPR'26}\end{tabular} & \xmark & \xmark & \xmark & 0.4306 & 59.49 & 0.3915 & 61.74 \\
\method{} (Ours) & \cmark & \cmark & \cmark & \textbf{0.5556} & \textbf{54.19} & \textbf{0.4691} & \textbf{47.11} \\
\bottomrule
\end{tabular}
\end{table}

\subsection{Ablations}
\label{sec:exp:ablations}
We ablate our design choices in \cref{tab:ablation} (setups in Supp.~Mat.) by removing individual components from our full \method{}. Without both human and scene memories, the model produces temporally more stable estimations than GRAFT due to our robust, temporally-aware initialisation. Yet it is much worse than the memory-enabled \method{} ablated below.

\begin{table}[t]
\centering
\caption{\textbf{Ablations on \hsihard.} Rows remove or replace components of the full \method{}. 
Both scene and human memory modules contribute to the performance improvements. }
\label{tab:ablation}
\footnotesize
\setlength{\tabcolsep}{5pt}
\renewcommand{\quad}{\hspace{0.8em}}
\begin{tabular}{lccc}
\toprule
Configuration & \contactf $\uparrow$ & \pampjpe $\downarrow$ & Accel $\downarrow$ \\
\midrule
\multicolumn{4}{l}{\emph{Full model}} \\
\method{} & {\bf  0.4172} & {\bf 55.41} & {\bf 9.5} \\
\quad w/o both memories & 0.3202 & 57.83 & 14.7 \\
\addlinespace[3pt]
\multicolumn{4}{l}{\emph{Scene memory}} \\
\quad w/o scene memory & 0.3267 & 55.59 & 10.8 \\
\quad \tsdf{} fusion for \nspnet{} & 0.3462 & 55.71 & 9.8 \\
\quad\quad w/o \state{} & 0.3219 & 58.05 & 12.0 \\
\quad w/o learned keep head & 0.3931 & 55.46 & 9.6 \\
\quad PCA based read head & 0.4039 & 55.55 & 10.0 \\
\addlinespace[3pt]
\multicolumn{4}{l}{\emph{Human memory}} \\
\quad ungated residual write & 0.3362 & 64.34 & 11.9 \\
\quad w/o \state{} & 0.4059 & 57.39 & 11.6 \\
\bottomrule
\end{tabular}
\end{table}
\noindent\textbf{Scene memory.} Removing the scene memory from our \method{} significantly reduces the \contactf{} from 0.42 to 0.33 as the refiner only sees the current frame and the inpainted first frame. Naive \tsdf{} fusion in place of \nspnet{} recovers only a small part of this degradation (0.35). Our proposed learned keep head further filters out noisy observations without which the \contactf{} drops to 0.39. One can also accumulate the filtered observations using PCA to read out position and normals for body probes. This is yet suboptimal to our learned read head which is trained to reason geometry from noisy observations. 

\noindent\textbf{Human memory.}
Without the human memory, \contactf{} decreases to 0.41, \pampjpe{} increases by 2.0\,mm and the acceleration
error rises from 9.5 to 11.6. The human memory benefits not only the model using our \nspnet{} but also the naive scene memory based on \tsdf{} fusion where 
it raises \contactf{} from 0.32 to 0.35 and lowers \pampjpe{} by 2.3\,mm. With an ungated residual write, \contactf{} falls from 0.42 to 0.34 and \pampjpe{} rises from 55\,mm to 64\,mm, below the model without any human memory. This variant starts close to ours and falls behind as the video goes on: over the last third of the \hsihard{} clips its \contactf{} is 0.25 against 0.42 with the gate, and on a 37\,s \rich{} video it diverges after about 13\,s (Supp.~Mat.). The trends hold on real video (\rich{}, Supp.~Mat.): \contactf{} falls from 0.61 to 0.54 without both memories, below \graft{}, to 0.58 without the scene and 0.57 without the human memory.

\section{Conclusion}
\label{sec:conclusion}
We presented \method{}, a streaming method that reconstructs humans, scene, camera and
contact from a monocular video. Its scene memory, \nspnet{}, answers body probes from all scene observations so
far, including on surfaces the human occludes, and a gated human memory carries pose and interaction
evidence across frames. On \rich{} and \hsihard{}, \method{} reaches 1.9$\times$ and 1.8$\times$ the \contactf{} of
the strongest video baseline and gives the lowest pose and world-frame errors. Its RGB-only reconstructions are
also better pseudo-labels than the labels optimised from the two-camera RGB-D capture of \embod{}.
\method{} assumes a static scene and inherits the errors of its foundation models. Extending the scene memory to objects that the human moves is a natural next step.

\iftoggle{cvprfinal}{%
\paragraph{Acknowledgements.}
We thank the whole RVH team for the support.
The authors thank the International Max Planck Research School for Intelligent Systems (IMPRS-IS) for supporting PYM.
IS and GPM were supported by the German Federal Ministry of Education and Research (BMBF): T\"ubingen AI Center, FKZ: 01IS18039A, by the Deutsche Forschungsgemeinschaft (DFG, German Research Foundation) -- 409792180 (Emmy Noether Programme, project: Real Virtual Humans).
GPM is a member of the Machine Learning Cluster of Excellence, EXC number 2064/1 -- Project number 390727645 and is supported by the Carl Zeiss Foundation.
}{}

{\small
\bibliographystyle{ieeenat_fullname}
\bibliography{main}
}

\clearpage
\appendix
\renewcommand{\new}[1]{#1}
\providecommand{\supplwebsitebody}{    \centering
    \includegraphics[width=\linewidth]{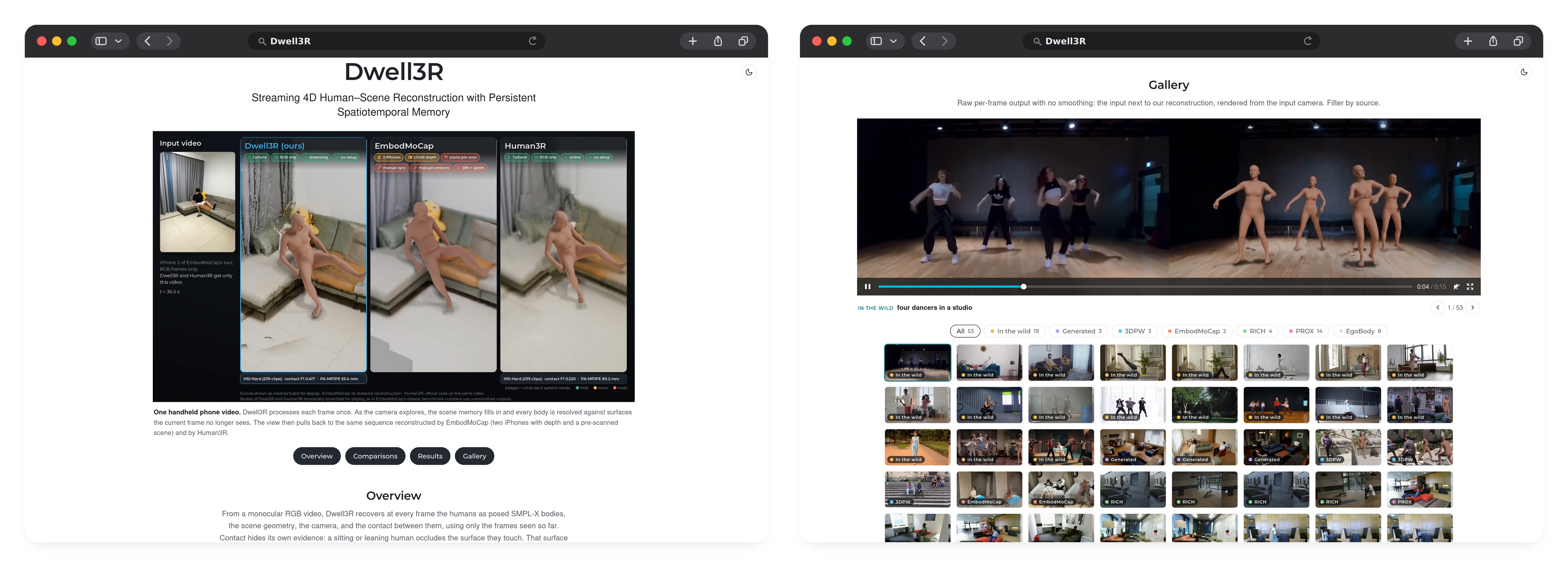}
    \supplcaption{\textbf{Supplementary web page.} The page compares \method{} with the baselines on video (left) and shows a gallery of reconstructions on in-the-wild, generated and benchmark videos (right).}
    \label{fig:suppl_website}
}
\providecommand{\supplcaption}{\caption}
\providecommand{\supplwebsitefigure}{\begin{figure*}[t]\input{sections/appendix_webfig}\end{figure*}}
\supplwebsitefigure

We encourage readers to open the supplementary web page (\cref{fig:suppl_website}). It opens with the supplementary
video and shows video comparisons against the baselines and a gallery of reconstructions on in-the-wild, generated and
benchmark videos.
This document complements the main paper as follows.
\Cref{app:method} gives further details of the method: the human--scene initialisation, the neural surface probe, and the training of the two memories.
\Cref{app:validity} examines the geometric fidelity of the videos in \hsihard{} and the contact threshold, and \cref{app:contact-gt} the ground-truth contact of existing datasets.
\Cref{app:hsihard-stats} reports the statistics and contact labels of \hsihard{}.
\Cref{app:baselines} describes how the baselines are run, \cref{app:runtime} reports runtime, and \cref{app:scoring} gives the scoring configuration.
\Cref{app:ablation-rich} gives the ablation setups and repeats the ablation on \rich{}, \cref{app:gating} shows the human memory without gating on a long video, and \cref{app:future} discusses limitations and future work.

\section{Additional Method Details}
\label{app:method}

\subsection{Fast Human--Scene Initialisation}
\label{app:initialization}

\noindent\textbf{Human-free first frame.}
The inpainted human-free frame is prepended to the video and processed by \lingbot{} as a synthetic frame~0. The original first video frame is processed next, so both reconstructions share the same streaming coordinate frame. MoGe-2 also receives the prepended frame for metric-scale calibration.

\noindent\textbf{Human initialisation and tracking.}
Detections are associated one-to-one with the existing slots by pelvis distance. Each unmatched detection creates a new slot, while unmatched slots retain their memory for later reassociation.

\subsection{Neural Surface Probe Details}
\label{app:nsp-details}

\noindent\textbf{Memory representation.}
For a world-space observation $\vect{x}_i$, the integer voxel coordinate is computed component-wise as
\begin{equation}
    \vect{v}_i=\left\lfloor\frac{\vect{x}_i}{h}\right\rfloor.
\end{equation}
Observations with the same coordinate triplet share one voxel. Besides position and normal, each bank entry stores the \lingbot{} confidence, source depth, absolute viewing-angle cosine, distance to the human-mask boundary, acquisition frame, source-camera centre, and cross-frame free-space evidence. Each entry additionally carries soft human-segmentation cues and an agreement count accumulated over the frames observed after it. The keep and read networks derive their input features from these attributes, including observation age, current-frame visibility, and the depth residual obtained by reprojecting the sample into the current frame; the keep head does not receive the confidence.

The bank retains at most eight entries per voxel. Entries are ranked by \lingbot{} confidence, and the lowest-confidence entry is discarded when the voxel is full. A subsequent frame, once observed, marks a stored sample as \emph{seen through} when its ray observes valid geometry behind the sample by more than $\max(5\text{ cm},0.03z_o)$. Such a sample is excluded from surface reads.

\noindent\textbf{Keep-head architecture.}
For each centre observation, an MLP produces one query token. We gather up to eight nearest observations within $10$\,cm of it. A second MLP encodes each neighbour's measurement features together with its relative displacement and Fourier encoding. Four-head attention pools these keys and values into one neighbourhood vector; concatenating it with the centre feature and applying an output MLP produces the keep logit. Missing and out-of-radius neighbour slots are masked.

\noindent\textbf{Read head and displayed surface.}
The read head uses all accepted observations within $0.75$\,m, up to a maximum of 64. When fewer observations are available, it uses the shorter set and masks invalid slots. The anchor is the projection of the query onto the plane fitted to its closest eight observations. The query token is built from the anchor offset $\vect{a}-\vect{p}$ and the anchor normal $\vect{n}_a$, and the network applies two cross attention layers over the observation tokens. The network predicts a residual from the local geometric anchor, bounded element-wise to $10$\,cm; its zero-initialised scalar gate makes the initial read equal to that anchor. For the displayed scene, we evaluate the keep head over all stored observations and retain the original positions and normals whose keep probability exceeds the acceptance threshold.

\subsection{Training Alignment and Query Construction}
\label{app:nsp-training}

For each training frame, we align the \lingbot{} reconstruction to the metric ground-truth scene with a robust similarity transform comprising scale, rotation, and translation. The fit favours visible scene correspondences within $2$\,m of the pelvis. The scene bank contains the observations available up to the current frame.

\begingroup%
\noindent\textbf{Objective.}
The keep and read heads $\phi_{\mathrm{keep}},\phi_p$ are trained with direct geometric supervision, without the human
refiner in the loop. For a query $\vect{p}$ at time $t$, the target is the
closest point on the ground-truth surface observed by time $t$, together with its normal. The read head is
supervised by an $\ell_1$ surface-point loss, a cosine normal loss and a confidence loss, and the keep head by a
binary loss on whether the observation lies on the ground-truth scene. An agreement term requires the surface
answers for matching static queries in adjacent frames to agree, which reduces temporal variation in the
predicted surface:
\begin{equation}
  \label{eq:nsp-loss}
  \begin{aligned}
    \set{L}_{\mathrm{NSP}}
      ={}& \set{L}_{\mathrm{point}}
      +\lambda_n\set{L}_{\mathrm{normal}}
      +\lambda_q\set{L}_{\mathrm{confidence}}\\
      &+\lambda_k\set{L}_{\mathrm{keep}}
      +\lambda_{\mathrm{ac}}\set{L}_{\mathrm{agreement}}.
  \end{aligned}
\end{equation}
\endgroup

\noindent\textbf{Query sampling and losses.}
Training query points are drawn from the body probes and their perturbed copies, sampled body
vertices, points near observed surfaces and points near bank observations. A bank observation is labelled valid or invalid according to its distance to the complete
ground-truth scene, and the keep loss is a class-balanced binary cross-entropy. The confidence loss is binary cross-entropy on $c$, with target one when
the predicted point lies within $2$\,cm of its ground-truth target. For the agreement loss, we
match static queries between consecutive sampled training frames whose ground-truth targets
coincide, and penalise the
world-space $\ell_1$ distance between their predicted points and the cosine discrepancy between
their predicted normals. Scene scale and the temporal spacing of observations are augmented
during training.

\subsection{Training the Persistent Human Memory}
\label{app:mem-training}
\begingroup%
We train only the memory initialisation $\mat{M}^H_\text{init}$, the cross attention layers and the gating
parameters.  Losses are applied to the intermediate predictions of the three
refinement iterations in each frame and averaged over the clip.

The objective supervises both the body reconstruction and its relation to the scene,
\begin{equation}
  \label{eq:loss}
  \set{L}_{\mathrm{mem}}
      = \set{L}_{\mathrm{r}}
      +\lambda_{v}\set{L}_{v}
      +\lambda_s\set{L}_{\mathrm{scene}}
      +\lambda_c\set{L}_{\mathrm{con}}
      +\lambda_p\set{L}_{\mathrm{pen}}.
\end{equation}
$\set{L}_{\mathrm{r}}$ supervises the global, body and hand rotations. $\set{L}_{v}$ measures the $\ell_1$
error of vertices and joints in both camera and root-centred coordinates, and thereby supervises placement and
shape through the reconstructed body. $\set{L}_{\mathrm{scene}}$ matches the predicted body-to-scene vectors
to those of the ground-truth body. Finally, $\set{L}_{\mathrm{con}}$ attracts ground-truth contact vertices to
the scene, and $\set{L}_{\mathrm{pen}}$ penalises penetrating vertices.
\endgroup

\subsection{Optimisation}
\label{app:optim}
Both memories are trained with AdamW, with gradients clipped to
unit norm. \nspnet{} is trained for 16k steps at a peak learning rate of $5\times10^{-4}$ under a one-cycle schedule, with
a weight decay of $10^{-4}$. The \state{} is trained for 7k iterations at a learning rate of $3\times10^{-5}$, with a
linear warm-up over 250 iterations followed by cosine decay, on four NVIDIA H100 GPUs with one clip per GPU.

\section{Geometric fidelity of \hsihard}
\label{app:validity}
We render every clip of \hsihard{} from the captured motion, the scene geometry and the camera path.
The video model only makes the rendered RGB videos  photorealistic, conditioned on the rendered depth and segmentation.
The generated videos of \hsihard{} stay faithful to the geometry they are conditioned
on. We run off-the-shelf depth \citep{wang2025moge2}, segmentation
\citep{carion2025sam3segmentconcepts} and 2D keypoint \citep{xu2022vitpose} estimators on the
generated clips and on real \rich{} footage, and compare their predictions with the respective
ground truth (\cref{tab:validation}). Depth and keypoint errors on \hsihard{} are close to those on real
footage, and mask agreement is higher, since the \rich{} ground-truth body is unclothed.
\new{The two benchmarks also rank the five methods identically by \contactf{} (\cref{tab:main}).}
\begin{table}[t]
\centering
\caption{\textbf{Geometric fidelity of HSI-Hard}. We apply the same off-the-shelf estimators to generated HSI-Hard videos and real RICH footage and compare their predictions with the corresponding ground-truth geometry. Depth and keypoint errors on \hsihard{} are close to those on real footage.}
\label{tab:validation}
\footnotesize
\setlength{\tabcolsep}{4pt}
\begin{tabular}{lcc}
\toprule
 & \rich{} (real) & \hsihard{} \\
\midrule
Depth AbsRel near the human $\downarrow$        & 0.030 & 0.038 \\
Human mask IoU (\%) $\uparrow$                  & 83.5 & 91.6 \\
Keypoint median error (\% of human size) $\downarrow$ & 1.3 & 1.7 \\
Keypoint error at contact parts (cm) $\downarrow$ & 2.2 & 2.6 \\
\bottomrule
\end{tabular}
\end{table}

The monocular depth estimate is compared with the rendered ground-truth depth around the
human, after a per-frame scale-and-shift fit in inverse depth. The tracked video segmentation is
compared with the rendered visible-human mask, and the detected 2D keypoints with the projected
ground-truth joints, with errors normalised by human size.
At the body parts in contact, a whole-body keypoint estimator is comparably accurate on both, within 2.2\,cm of the ground
truth on real \rich{} footage and 2.6\,cm on \hsihard{}.

The lead of \method{} on \hsihard{} also holds when the contact threshold of the scoring rule (\cref{app:scoring})
is varied. \Cref{tab:threshold} raises it from 4\,cm to 10\,cm, and the margin over the strongest baseline grows from 0.13 to
0.19. With a stricter criterion that counts only vertices within 2\,cm of the surface, \method{} reaches 0.21 against 0.14 for
\graftfw{}.
\begin{table}[t]
\centering
\caption{\textbf{Contact threshold.} The \contactf{} on \hsihard{} at different contact thresholds ranging from 4\,cm (\cref{tab:main}) to 10\,cm. Our method consistently outperforms baselines in different thresholds.}
\label{tab:threshold}
\footnotesize
\setlength{\tabcolsep}{7pt}
\begin{tabular}{lcccc}
\toprule
Method & 4\,cm & 6\,cm & 8\,cm & 10\,cm \\
\midrule
\graftfw & 0.2860 & 0.3503 & 0.3902 & 0.4215 \\
\humanthreer & 0.2201 & 0.2894 & 0.3498 & 0.3995 \\
\unish & 0.2382 & 0.2874 & 0.3282 & 0.3668 \\
\joshthreer & 0.0930 & 0.1193 & 0.1423 & 0.1624 \\
\midrule
\method{} & {\bf 0.4172} & {\bf 0.5161} & {\bf 0.5749} & {\bf 0.6157} \\
\bottomrule
\end{tabular}
\end{table}

\section{Ground-truth contact in existing datasets}
\label{app:contact-gt}
\begin{figure*}[t]
  \centering
  \includegraphics[width=\textwidth]{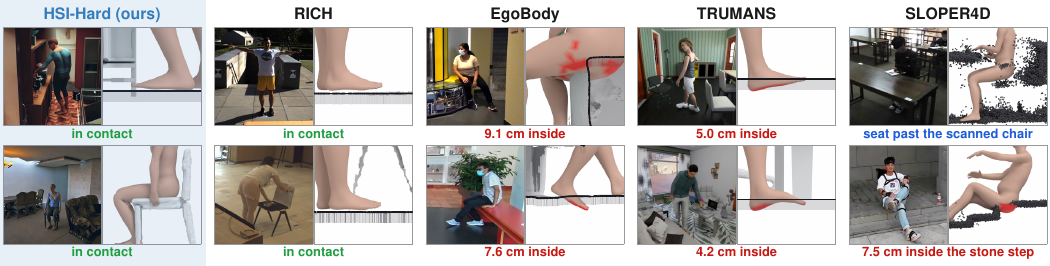}
  \caption{\textbf{Ground-truth contact in \hsihard{} and four video datasets.} Each example shows the input
  frame and a true-scale section through the contact, with the part of the body inside the ground-truth scene
  in red. 
  Existing datasets like \egobody{}~\citep{zhang2022egobody} and \trumans{}~\citep{jiang2024truman} exhibit various kinds of penetrations with the scene.
  \new{For \sloper{}, the ground-truth body is drawn with the released LiDAR points. In its first example the body
  sits in front of the scanned chair with no surface under the seat, and in the second the seat lies inside the
  scanned step.}}
  \label{fig:contact_quality}
\end{figure*}

\new{\Cref{fig:contact_quality} examines the ground-truth contact of the video datasets in \cref{tab:datasets}.
For each dataset we measure the signed distance between the supporting part of the ground-truth body and the
ground-truth scene, taking the soles in standing frames and the buttocks and thighs in seated frames. Seated frames
are measured on rigid supports only, since sofas and cushions deform under the human.

The soles penetrate the floor by more than 2\,cm in none of the standing frames of \hsihard{}, in 0.1\% of those of
\rich{} and in 0.4\% of those of \sloper{}, against 20\% in \egobody{} and 73\% in \trumans{}. On furniture, the seat in \hsihard{} rests on the captured chair, at a median of 1.0\,cm inside its
surface. \egobody{} places the seat more than 2\,cm inside rigid benches in 84\% of its seated frames. \sloper{} is
recorded mostly outdoors with a LiDAR scan that resolves furniture only in part, and its seat floats more than 4\,cm
above the support in 37\% of the seated frames. Its ground contact is as accurate as that of \rich{}, and the rating in
\cref{tab:datasets} is given for its contact with furniture.}

\section{\hsihard{} statistics and contact labels}
\label{app:hsihard-stats}
\hsihard{} contains 239 clips of \chairsdata{} and \circledata{} interactions, set in 55 HM3D~\citep{ramakrishnan2021hm3d}
scans and in the scenes of \circledata{}. All clips are
rendered at 1280$\times$704 and 30\,fps with up to 240 frames, for about 56k frames or 31 minutes.

The contact ground truth is computed from the ground-truth geometry.
The ground-truth \smplx{} body is tested against the ground-truth scene mesh, with the rule
of \cref{app:scoring} applied to all body vertices.

\section{Baseline protocols}
\label{app:baselines}
All methods take the RGB video as input and estimate the camera, the humans and the scene from it, without
ground-truth intrinsics. For every method, contact is
computed with the rule of \cref{app:scoring} between the reconstructed body, converted to \smplx{} where necessary, and
the scene reconstructed by that method, following prior work~\citep{ym2025physic,ym2026graft}. \humanthreer{}, \unish{}
and \joshthreer{} are run with their released checkpoints and configurations, and their scene is the
geometry they reconstruct, with the humans removed. \humanthreer{} uses the TTT3R update~\citep{chen2026ttt3r}, and
\joshthreer{} takes the body pose from an off-the-shelf video estimator ($\dagger$ in \cref{tab:main}).
\graftfw{} is run with its released model on each frame independently, with a human-free image
for every frame of a moving-camera video. 

\new{\method{} uses one human-free first frame per video, and \cref{tab:main} reports the video-based baselines as released.
Given the same frame, which supplies the geometry hidden behind the human, their \contactf{} rises by 0.01 to 0.02, the
ranking of all methods is unchanged, and \method{} remains ahead of the strongest of them by 0.17 on \hsihard{} and 0.27 on
\rich{}. The frame is passed through the geometry backbone of each baseline, aligned to its scene as in
\graft{}~\citep{ym2026graft} and added to the scene against which contact is computed.}

\new{The code and checkpoints of \unicon{} were not available at the time of writing.} \Cref{fig:baselines}
uses the clips of its project page and shows the reconstructions published there, with the other methods run on the same
clips. \embod{} reconstructs from two synchronised RGB-D videos and a pre-scanned scene, and we compare with it through the
labels it produces (\cref{tab:embod}). \graft{} is trained from scratch on the 210
\embod{} videos, once with the released labels and once with the reconstructions of \method{} on the same videos. Frames,
training recipe and number of steps are identical, and both models are evaluated on \prox{} and \rich{}.

\section{Runtime}
\label{app:runtime}
\label{app:runtime-breakdown}
\Cref{tab:runtime} reports the per-frame runtime of all methods on an NVIDIA H100. The timings cover every network,
including detection and segmentation, and exclude video decoding and model loading. The human-free first frame is
inpainted once per video in 8.0\,s, which over a clip of 240 frames gives the 0.41\,s per frame of the main text.
 \graftfw{} uses one for every frame of a moving-camera video, at 7.7\,s per frame.
\begin{table}[t]
\centering
\caption{\textbf{Runtime.} Milliseconds per frame on one NVIDIA H100 for one \hsihard{} clip and one
\rich{} video. The last column is the time to inpaint the human-free image, once per video for \method{} and the
video-based baselines given the same frame (\cref{app:baselines}), and per frame for \graftfw{} with a moving
camera ($^{\ast}$).}
\label{tab:runtime}
\footnotesize
\setlength{\tabcolsep}{4pt}
\begin{tabular}{lccc}
\toprule
Method & \hsihard{} clip & \rich{} video & Human-free image \\
\midrule
\method{} (ours) & 377 & 365 & 8.0\,s once per video \\
\humanthreer{} & 140 & 168 & 8.0\,s once per video \\
\unish{} & 152 & 227 & 8.0\,s once per video \\
\joshthreer{} & 148 & 174 & 8.0\,s once per video \\
\addlinespace[2pt]
\graftfw{} & 408 & 453 & 7.7\,s per frame$^{\ast}$ \\
\bottomrule
\end{tabular}
\end{table}

\section{Scoring configuration}
\label{app:scoring}
Contact is decided for every body vertex with the criterion of \graft{}~\citep{ym2026graft} at a threshold of 4\,cm; the
same rule is applied to the ground-truth body against the ground-truth scene, and
precision, recall and \contactf{} pool the per-vertex decisions over all humans
and frames of a benchmark.
Acceleration error is measured on root-relative joints at 30\,fps with finite
differences over consecutive detections of the same human. \wampjpe{} follows the
convention of WHAM~\citep{wham:cvpr:2024}: each track is cut into windows of 100 valid frames, one similarity
transform with scale is fitted per window over all joints of its frames, and the
per-frame errors are averaged over frames; it uses the 22 SMPL-X body joints and each
method's own world frame. \graftfw{} has no world frame and is evaluated in its camera frame.

\section{Ablation setups and ablations on \rich}
\label{app:ablation-rich}
All rows of \cref{tab:ablation} share the inputs, the initialisation and, unless stated otherwise, the weights of the
full model. Without the scene memory, the refiner queries
the current frame and the human-free first frame only. \new{The \tsdf{} row replaces \nspnet{} with a \tsdf{} volume of 2.5\,cm voxels into which the same depth maps, camera
poses and human masks are integrated frame by frame, together with the human-free first frame.}
\new{Without the learned keep head, the stored observations are selected by the backbone confidence alone,} and the PCA based read
head returns the plane-fit anchor without the learned correction. 
Without the \state{}, the refiner receives no temporal input. 
The ungated variant is trained with the recipe of the full model and replaces the gated write with the plain residual
write $\mat{M}^{\ell}=\mat{M}^{\ell-1}+\operatorname{Attn}(\mat{M}^{\ell-1},\mat{F}^{\ell-1})$.

\new{\Cref{tab:ablation_rich} repeats the ablation on the real videos of \rich{}. Both memories contribute as on \hsihard{}.
Removing both lowers \contactf{} by 0.063, removing the scene memory alone by 0.026 and removing the \state{} alone by 0.039.
\rich{} is recorded with static cameras and its humans are mostly unoccluded, so the supporting surface is usually
visible in the current frame. Its scenes are large,
and the reconstruction accumulated over a video contains noise and spurious points left by the moving humans. The
learned keep head removes them and is worth 0.13 \contactf{} on \rich{} against 0.02 on \hsihard{}. Without it,
\contactf{} falls from 0.60 to 0.47, and \tsdf{} fusion, which retains every observation, reaches 0.52. On \rich{} both variants fall below the model without
a scene memory, whereas on \hsihard{} they remain above it (\cref{tab:ablation}); on real video the scene memory relies
on its learned keep head.}

Without the gate, the human memory collapses on these videos (\contactf{} 0.23, \pampjpe{} 109\,mm;
\cref{fig:gating_curve}).
\begin{table}[t]
\centering
\caption{\textbf{Ablations on \rich.} The ablation of \cref{tab:ablation} on the 158 test videos of \rich{}. Both memories contribute on real video, and the scene memory relies on its learned keep head.}
\label{tab:ablation_rich}
\footnotesize
\setlength{\tabcolsep}{5pt}
\renewcommand{\quad}{\hspace{0.8em}}
\begin{tabular}{lccc}
\toprule
Configuration & \contactf $\uparrow$ & \pampjpe $\downarrow$ & Accel $\downarrow$ \\
\midrule
\multicolumn{4}{l}{\emph{Full model}} \\
\method{} & {\bf 0.6049} & 33.76 & {\bf 10.1} \\
\quad w/o both memories & 0.5419 & 36.80 & 15.1 \\
\addlinespace[3pt]
\multicolumn{4}{l}{\emph{Scene memory}} \\
\quad w/o scene memory & 0.5793 & {\bf 33.56} & 11.1 \\
\quad \tsdf{} fusion for \nspnet{} & 0.5187 & 33.90 & 10.2 \\
\quad w/o learned keep head & 0.4749 & 33.87 & 10.4 \\
\quad PCA based read head & 0.5981 & 33.75 & 10.5 \\
\addlinespace[3pt]
\multicolumn{4}{l}{\emph{Human memory}} \\
\quad ungated residual write & 0.2259 & 108.98 & 19.6 \\
\quad w/o \state{} & 0.5660 & 36.67 & 13.6 \\
\bottomrule
\end{tabular}
\end{table}

\section{Human memory without gating}
\label{app:gating}
\begin{figure}[t]
  \centering
  \includegraphics[width=\linewidth]{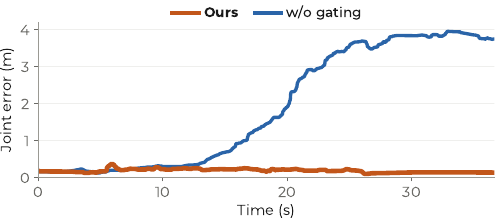}
  \caption{\textbf{Human memory without gating on a long video.} Joint error against ground truth on a
  37\,s \rich{} video. Both models start close to each other. Without the gate, the memory
  diverges after about 13\,s and the error reaches 4\,m, while the gated memory of \method{} stays stable.}
  \label{fig:gating_curve}
\end{figure}

\begin{figure*}[t]
  \centering
  \includegraphics[width=\linewidth]{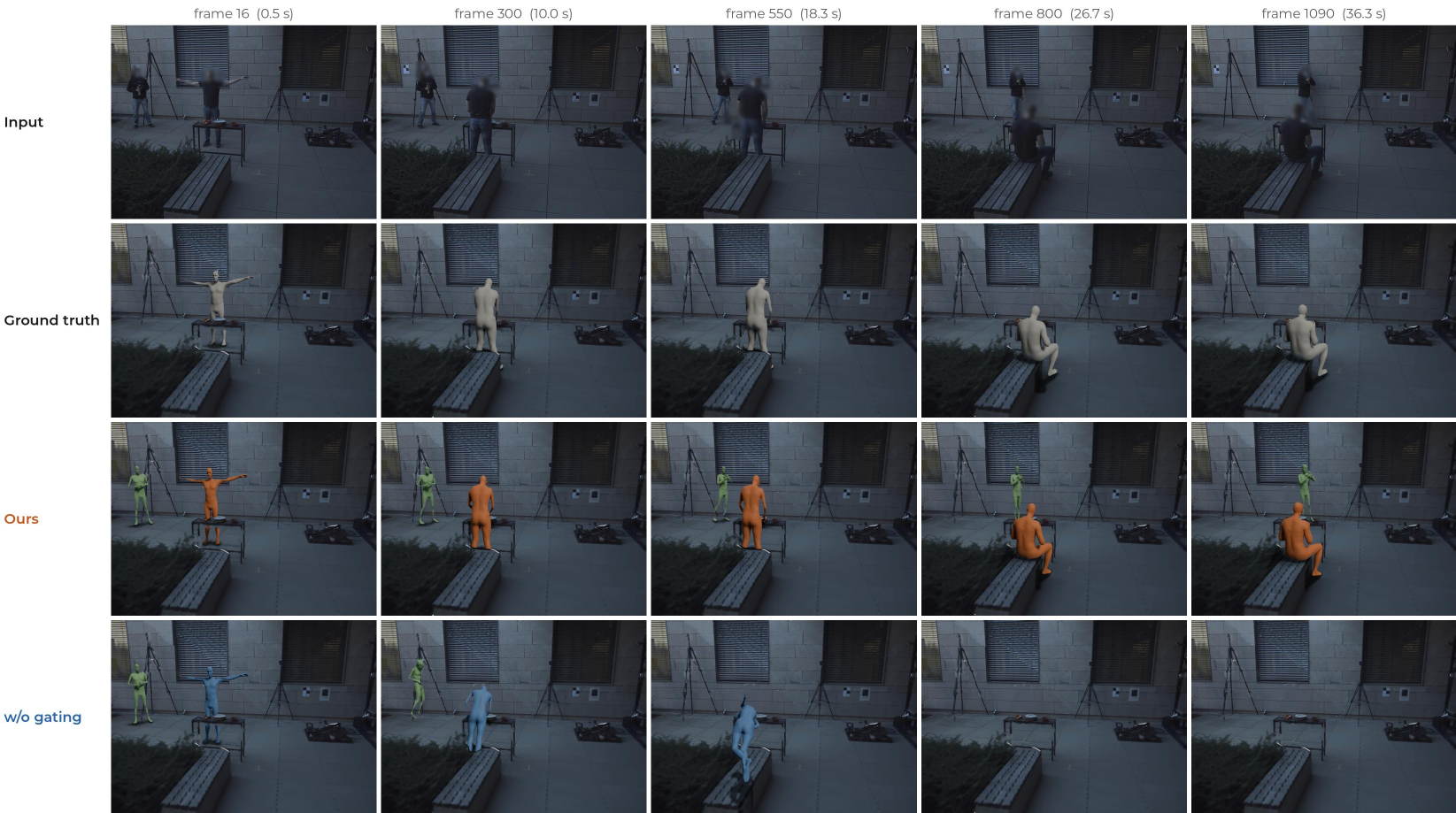}
  \caption{\textbf{Frames of the video in \cref{fig:gating_curve}.} Without the gate, the body is deformed at
  18\,s and has left the image at 27\,s; \method{} follows the ground truth throughout.}
  \label{fig:gating_stills}
\end{figure*}

\new{\Cref{fig:gating_curve,fig:gating_stills} compare the human memory of \method{} with the ungated variant of the
ablation on a 37\,s video of \rich{}. Both models start close to
each other. The ungated memory then drifts and diverges after about 13\,s, whereas the gated memory remains stable to
the end of the video, which is what permits streaming over long videos.}

\section{Limitations and future work}
\label{app:future}
\new{\method{} reconstructs humans in a static scene. Objects that a human carries or moves, and other moving
objects in the background, are outside its scope. They are the subject of human--object
reconstruction~\citep{xie2023vistracker,xie2026cari4d}, and extending the scene memory to them would
reconstruct contact with dynamic objects as well.}
\method{} trains only its two memories on top of frozen pretrained models, and can therefore be trained
with limited data. Adapting the geometry backbone and the human-free first frame jointly with the memories requires more
video with scene ground truth.

\end{document}